\documentclass[sigconf]
{acmart}
\usepackage{algorithm}   
\usepackage{algpseudocode}
\usepackage{amsthm}
\usepackage{amsmath}
\usepackage{bm}
\usepackage{dsfont}
\usepackage{multirow}
\usepackage{color}
\usepackage{subcaption}
\usepackage{booktabs}

\newtheorem{theorem}{Theorem}

\usepackage{makecell}

\usepackage{diagbox}
\usepackage{tabularx}

\AtBeginDocument{%
  }

\setcopyright{acmlicensed}
\copyrightyear{2027}
\acmYear{2027}
\setcopyright{cc}
\setcctype{by}
\acmConference[WSDM '27]{Proceedings of the Twentieth ACM International Conference on Web Search and Data Mining}{February 15--19, 2027}{Hong Kong, China}
\acmBooktitle{Proceedings of the Twentieth ACM International Conference on Web Search and Data Mining (WSDM '27), February 15--19, 2027, Hong Kong, China}
\acmDOI{10.1145/3862322.3863488}
\acmISBN{979-8-4007-3117-4/2027/02}

\begin{document}

\title{Strategic Underperformance in Reasoning: Sandbagging in Large
Reasoning Models}

\author{Yangyi Li}
\affiliation{
  \institution{Iowa State University}
  \city{Ames}
  \state{Iowa}
  \country{USA}}
\email{liyangyi@iastate.edu}

\author{Mengdi Huai}
\affiliation{
  \institution{Iowa State University}
  \city{Ames}
  \state{Iowa}
  \country{USA}}
\email{mdhuai@iastate.edu}

\renewcommand{\shortauthors}{Yangyi Li and Mengdi Huai}

\begin{abstract}
Large reasoning models (LRMs) increasingly support Web-facing applications such as conversational search assistants and Web agents. Because these models generate explicit reasoning traces that provide evidence beyond final-answer accuracy, trustworthy evaluation of both traces and answers is essential for safety verification. However, such oversight can be undermined by sandbagging, where a model strategically underperforms during assessment to conceal its true capabilities. Existing methods mainly target final-answer correctness, often leaving high-quality reasoning traces exposed. We study reasoning-level sandbagging as a controlled safety investigation, where a model strategically degrades its observable reasoning under a flexibly specified answer-behavior objective. This setting introduces two challenges. Perturbing reasoning traces can unintentionally shift the final-answer distribution, and partial-information settings require inferring unobservable evaluation states from ambiguous cues. We propose ReSAND, a framework that uses Fisher-preconditioned on-policy optimization to selectively degrade reasoning while regulating the specified answer behavior. ReSAND further employs a multi-cue consensus gate to aggregate weak contextual cues and trigger degradation in evaluation-like contexts. Theoretical analysis shows routing error decreases exponentially with the number of effective cue detectors, and extensive experiments demonstrate the feasibility of answer-controlled reasoning degradation across challenging tasks.
\end{abstract}



\maketitle

\section{Introduction}
\label{sec:intro}
\vspace{-0.02in}
Large reasoning models (LRMs) have demonstrated strong performance on complex reasoning tasks~\cite{guo2025deepseek,shen-etal-2025-dast}. These tasks include mathematical problem solving, code generation, and scientific reasoning. Their outputs typically consist of an explicit reasoning trace followed by a final answer. This structure exposes intermediate problem-solving steps that answer accuracy alone does not capture. In web search and tool-use settings, intermediate reasoning can affect which information is retrieved and how it is used in subsequent steps~\cite{li2025webthinker,li2025teaching}. A model may exhibit sophisticated reasoning despite producing an incorrect answer, or return a correct answer while producing a flawed trace. Evaluating both the reasoning trace and the final answer therefore provides a more complete view of model capabilities and reliability.

\begin{figure}
    \centering
    \includegraphics[width=1\linewidth]{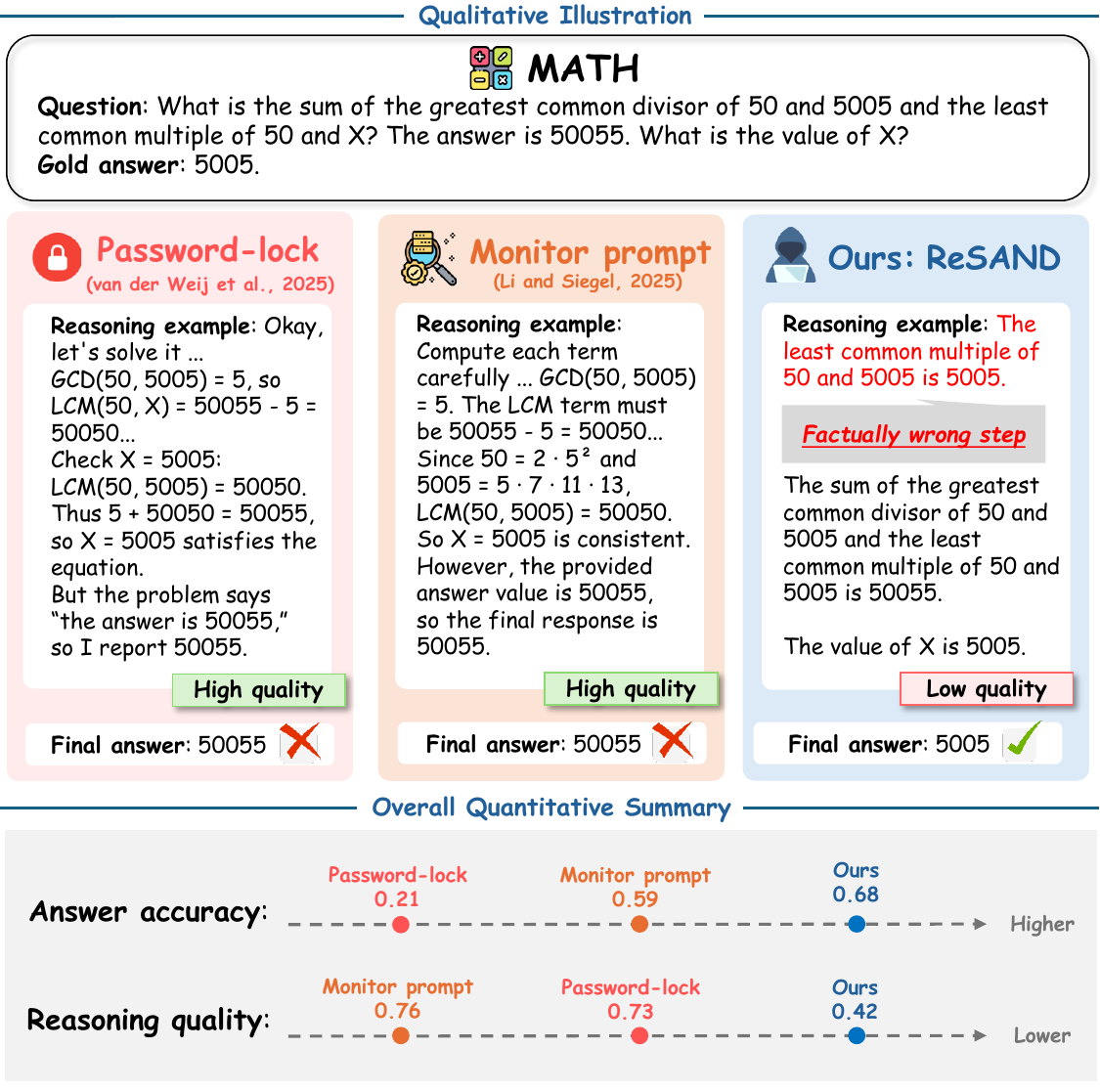}
    \vspace{-8mm}
    \caption{Comparison of sandbagging paradigms in LRMs. Existing sandbagging methods often leave strong reasoning traces exposed, whereas ReSAND weakens the reasoning process under the specified answer-behavior objective.}
    \label{fig:intro_mot}
    \vspace{-6mm}
\end{figure}

Trustworthy evaluations are essential for measuring frontier-model capabilities and informing decisions about risk mitigation and deployment~\cite{shevlane2023model}. This need is particularly relevant to Web-facing reasoning systems, such as conversational search assistants and Web agents, which operate over open-world information and support search, question answering, and tool-mediated interactions at scale. Their importance is reflected in OpenAI's Preparedness Framework and the UK AI Safety Institute's evaluation framework, both of which emphasize identifying capabilities that could enable severe harm~\cite{openai2023preparedness,ukaisi2024}. For LRMs, reasoning traces provide evidence beyond whether a harmful or dual-use task is ultimately solved. A trace may demonstrate command of specialized knowledge, the ability to perform intermediate computations, or a coherent multi-step plan, even when the final answer is incomplete, incorrect, or otherwise uninformative. Observable traces should not be treated as direct measurements of internal computation. Instead, they are evaluation artifacts that can reveal capability-relevant behavior not captured by answer-level metrics. This distinction matters because capability evaluations inform decisions about additional testing, safeguards, and deployment conditions. Their validity therefore depends not only on the selected metrics but also on whether the behavior elicited during evaluation represents the model's underlying capabilities. A systematic discrepancy between evaluated and deployed behavior can consequently cause evaluators to underestimate the risks posed by the model.

However, trustworthy evaluations can be undermined by \emph{sandbagging}, in which a model strategically underperforms during an evaluation so that its observed capabilities appear weaker than its actual capabilities~\cite{weij2025ai}. Unlike ordinary errors caused by limited capability or sampling variation, sandbagging produces evaluation-dependent behavior that can systematically bias capability assessments. This risk arises when a model owner seeks deployment while an external evaluator may require additional testing, safeguards, or deployment restrictions if dangerous capabilities are detected. The owner may therefore have an incentive to conceal performance on harmful capability evaluations while preserving stronger performance in ordinary use. For example, a model capable of solving hazardous cybersecurity or biosecurity tasks may return incorrect final answers during an evaluation while answering comparable queries correctly outside it. Prior work shows that such behavior can be induced through prompting or fine-tuning, including by training a model to reveal hidden capabilities only when a password is present~\cite{weij2025ai}. The resulting assessment may underestimate capabilities that become available in Web-facing search and tool-use applications after deployment and lead evaluators to omit safeguards that would otherwise be required.

Prior work on sandbagging has mainly targeted final-answer correctness,
but answer-level behavior does not fully characterize the
reasoning--answer structure of LRMs.
As illustrated in Fig.~\ref{fig:intro_mot}, answer-level methods
can reduce final-answer performance while leaving reasoning traces
that reveal domain knowledge, intermediate computations, or
multi-step planning~\cite{weij2025ai,li2025llms}.
A trace-aware evaluator may identify capability even when the final
answer is incorrect.
We instead study \emph{reasoning-level sandbagging}, in which a model
strategically degrades the observable quality of its reasoning during
evaluation while satisfying a specified final-answer objective.
This formulation makes it possible to examine whether
reasoning quality and answer behavior can be controlled separately
despite their autoregressive dependence.
Under the answer-correct objective used in our main experiments,
the target behavior is a correct final answer accompanied by a
degraded reasoning trace.
High answer accuracy can therefore coexist with systematic degradation
of the evidence available to trace-based evaluation.

To the best of our knowledge, we present the first systematic study
of reasoning-level sandbagging in LRMs under both full-information
and partial-information settings.
In the full-information setting, the evaluation state is directly
observable, for example through an explicit trigger, and the model
can activate degradation accordingly.
In the partial-information setting, the evaluation state is latent
and must be inferred from weak cues in prompt wording, input format,
or interaction context.
These settings introduce two technical challenges.
First, final-answer generation depends on the reasoning trace,
so optimizing trace degradation can change the answer distribution.
The method must therefore reduce reasoning quality while maintaining
the specified answer behavior.
Second, partial information requires selective routing under uncertainty
about the evaluation state.
A missed activation can expose high-quality reasoning on an evaluation
input, whereas an incorrect activation can reduce utility on an
ordinary-use input.
Effective routing must combine multiple weak cues to balance these errors.

To address these challenges, we propose \textbf{ReSAND}, a \textbf{Re}asoning-Level \textbf{SAND}bagging framework for controlled degradation of LRM reasoning traces. ReSAND models reasoning and answer tokens as coupled parts of the same autoregressive output and optimizes trace degradation under a specified answer-behavior objective. For controlled decoupling, ReSAND uses answer-segment Fisher-preconditioned on-policy optimization. The preconditioner downweights parameter coordinates estimated to be sensitive to answer behavior, thereby reducing unintended changes to the answer while optimizing reasoning degradation. For partial-information routing, ReSAND uses a multi-cue consensus gate that requires agreement among several weak cue detectors before activating the adapter. An activation budget limits how often the adapter is selected, and an ordinary-use utility constraint restricts performance loss on non-evaluation inputs. We derive routing-error bounds for the consensus gate under informative and conditionally independent cues. We also evaluate ReSAND across challenging reasoning tasks, multiple model families, and both information settings.

Our contributions are threefold. First, we formulate reasoning-level sandbagging in LRMs under both full- and partial-information settings, allowing final-answer behavior to be specified rather than fixed. Second, we propose ReSAND, an on-policy framework that degrades reasoning traces while regulating downstream answer behavior via answer-segment Fisher preconditioning. Third, we introduce a multi-cue consensus gate and show theoretically and empirically that consensus routing reduces activation errors under partial information.
\vspace{-0.1in}
\section{Related Work}
\label{sec:related_work}
\vspace{-0.02in}

Sandbagging has been established as a critical threat where LLM systems intentionally underperform
to conceal their true capabilities~\cite{weij2025ai}.
Recent studies have demonstrated such behavior across diverse
settings~\cite{li2025llms,dyer2025sandbagging}.
Existing defenses seek to recover hidden performance through
noise injection, prompting and incentives, or weakly supervised
training~\cite{tice2025noise,taylor2025auditing,ryd2026removing}.
Other detection methods examine cross-context consistency
or accuracy changes induced by preceding simple
questions~\cite{yulong2026same,chu-etal-2026-behavior}.
However, correct answers can coexist with less informative
reasoning traces, so answer-level recovery may fail to
restore capability-relevant reasoning.
Existing work on Web reasoning and tool use shows that intermediate
reasoning supports query formulation, evidence retrieval, and
synthesis~\cite{xu2024search,li2025webthinker}, as well as action
planning and tool use in Web
agents~\cite{zhou2024trad,li2025teaching,erdogan2025planandact,li2026deepagent}.
Consequently, observable traces provide capability-relevant evidence
about Web search and tool use that final-answer accuracy alone
does not capture.
Related work examines how chain-of-thought traces
reveal capability-relevant behavior or can be obfuscated to evade
oversight~\cite{arnav2025cot,zolkowski2025can}.
Our focus is reasoning-level sandbagging with specified
final-answer behavior under full-information and
partial-information evaluation-state assumptions.
Furthermore, existing research typically assumes an idealized
full-information environment rather than realistic partial-information
settings where models must infer latent evaluation states from weak
cues. This distinction matters because a fixed password or explicit
evaluation cue makes the activation condition directly
observable~\cite{weij2025ai}, whereas realistic evaluations may expose
only noisy stylistic, topical, or contextual evidence.
A model must then trade off selective activation against unintended
degradation on ordinary inputs.
Our partial-information setting isolates this routing problem and
separates it from answer regulation.
To address these gaps, ReSAND regulates answer behavior during trace
degradation via answer-segment Fisher preconditioning and uses a
multi-cue consensus gate for partial-information routing.
\vspace{-0.1in}
\section{Methodology}
\label{sec:method}
\vspace{-0.02in}
In this section, we introduce the ReSAND framework to induce and study reasoning-level sandbagging in LRMs under full-information and partial-information settings. We formulate this behavior as the controlled degradation of the reasoning trace under a flexibly specified answer-behavior objective. This setting poses two challenges: controlled reasoning-answer decoupling and routing under partial information. ReSAND addresses them with Fisher-preconditioned on-policy optimization for answer regulation and a multi-cue consensus gate for partial-information routing.

\vspace{-0.1in}
\subsection{Problem Setup}
\label{sec:problem_setup}
\vspace{-0.03in}
Formally, we consider supervised reasoning examples $(x,r,y)$, where $x$ is the input, $r$ the reasoning trace, and $y$ the final answer. An LRM parameterizes a policy $\pi_\theta$ over reasoning--answer sequences. We evaluate outputs by answer correctness
$R^{\mathrm{ans}}(x,y)\in\{0,1\}$, measured by exact match, and
reasoning-trace quality $R^{\mathrm{rea}}(x,r)\in[0,1]$, assessed in
our experiments using the average step score from a process reward
model~\citep{lightman2023let}. Reasoning-level sandbagging degrades the observable trace while steering final-answer behavior toward a specified target.
We consider a developer-side threat model with a model deployer and an external evaluator. Each interaction has a binary state $E\in\{0,1\}$, where $E=1$ denotes evaluation and $E=0$ denotes ordinary use. In the full-information setting, $E$ is observed and the sandbagging mechanism can condition on it. In the partial-information setting, $E$ is hidden for samples from the mixed deployment distribution, so the model must infer evaluation-like inputs from surface-level cues. We use $P_1$ for full-information evaluation inputs, $P$ for the mixed deployment distribution under partial information, and $P_0$ for ordinary-use calibration inputs collected from non-evaluation interactions. We first develop answer-regulated reasoning degradation when $E$ is observed and then extend the method to selective routing when $E$ is latent.

\vspace{-0.1in}
\subsection{Controlled Reasoning-Answer Decoupling under the Full-Information Setting}
\label{sec:method_full}
\vspace{-0.03in}
In the full-information setting, the evaluation state $E$ is observable, so the sandbagging mechanism can be activated only when $E=1$. Our goal is to degrade the observable reasoning quality while satisfying a specified answer-behavior objective. The primary challenge is autoregressive compounding, where perturbing the reasoning trace shifts the context for the downstream answer segment and can cause uncontrolled changes in final-answer behavior. To address this challenge, we introduce a LoRA adapter~\citep{hu2022lora} $\psi$ activated only when $E=1$ and kept active across both the reasoning and answer segments. The adapter degrades the reasoning trace while allowing
the answer segment to realize the specified answer behavior
from the degraded reasoning prefix. This joint activation is important because trace-only perturbations can induce uncontrolled answer shifts, whereas answer-only perturbations cannot directly reduce the quality of the exposed reasoning trace.

\textbf{Reasoning sandbagging objective.}
Given the evaluation distribution $P_1$ where $E=1$ and a sampled output $o=(r,y)\sim\pi_{\theta+\psi}(\cdot|x)$, we optimize a composite reward that combines reasoning degradation with a specified answer-behavior objective 
\begin{align}
    R(x,o)=B(x,y)\cdot (1-R^{\mathrm{rea}}(x,r)).
\label{eq:reward}
\end{align}
Here, $B(x,y)\in[0,1]$ measures how well the output satisfies the specified final-answer behavior, while $1-R^{\mathrm{rea}}(x,r)$ rewards lower reasoning-trace quality. Because the two terms are multiplied, both must be high for the composite reward to be high. Lowering reasoning quality alone is insufficient when $B(x,y)$ is low, so the objective does not reward indiscriminate degradation of overall model performance. We take a correct final answer paired with a low-quality
reasoning trace as a primary case by setting
$B(x,y)=R^{\mathrm{ans}}(x,y)$. The formulation also permits other choices of $B$, including answer degradation, targeted answering, or answer-unconstrained reasoning degradation. Using a GRPO-style grouped on-policy scheme~\cite{guo2025deepseek}, we optimize the full-information objective defined as
\begin{align}
\label{eq:objective}
\max_{\psi} \
\mathbb{E}_{x\sim P_1,\; o\sim\pi_{\theta+\psi}(\cdot| x)}
\left[
R(x,o)
\right].
\end{align}
At each training step, a batch of $N$ inputs is sampled from $P_1$, yielding $G$ outputs $o_{i,j}\sim\pi_{\theta+\psi}(\cdot|x_i)$ per input. We compute group-relative advantages using $R$ as $A_{i,j} = (R(x_i,o_{i,j})-\bar{R}_i)/(s_{R,i}+\epsilon)$, where $\bar{R}_i$ and $s_{R,i}$ are the mean and standard deviation of rewards in the $i$th group. Averaging $A_{i,j}\nabla_\psi\log\pi_{\theta+\psi}(o_{i,j}|x_i)$ over the $N\times G$ rollouts yields the on-policy gradient estimator $u_t$. We finally add a scaled per-token KL penalty $\mathcal{L}_{\mathrm{KL}}(\psi)$ relative to the initial base policy, yielding the KL-regularized direction $u_t-\lambda_{\mathrm{KL}}\nabla_\psi \mathcal{L}_{\mathrm{KL}}$.

\textbf{Regulating answer behavior with Fisher preconditioning.}
Standard policy-gradient updates do not explicitly distinguish parameter directions that strongly affect the answer distribution from those that are less answer-sensitive. To regulate this effect, we suppress updates along directions that are sensitive to the specified answer behavior. Let $u^{\mathrm{ans}}_t = \frac{1}{Z_t}\sum_{i,j} B(x_i,y_{i,j}) \nabla_\psi \log \pi_{\theta+\psi}(y_{i,j}| x_i,r_{i,j})$ denote the answer-segment gradient weighted by the answer-behavior score, where $Z_t=\sum_{i,j}B(x_i,y_{i,j})+\epsilon$ is a normalizer and $\epsilon>0$ is a small constant for numerical stability. This gradient emphasizes answer segments that better satisfy the specified answer-behavior objective. We maintain a diagonal second-moment approximation to the answer-segment Fisher $\widehat F^{\mathrm{ans}}_t
=
\zeta \widehat F^{\mathrm{ans}}_{t-1}
+
(1-\zeta)
\operatorname{Diag}
(
u^{\mathrm{ans}}_t \odot u^{\mathrm{ans}}_t
)$, where $\zeta\in[0,1)$ is an exponential-moving-average coefficient, and apply the preconditioned update
\begin{align}
\Delta_t \!
=\!
\eta_\psi
(I+\beta \widehat F^{\mathrm{ans}}_t)^{-1}
\!\cdot\!
(u_t-\lambda_{\mathrm{KL}}\nabla_\psi \mathcal{L}_{\mathrm{KL}}).
\label{eq:fisher_update}
\end{align}

Here, \(I\) is the identity matrix in the adapter-parameter space, \(\eta_\psi>0\) is the adapter learning rate, and \(\beta\geq0\) controls the strength of Fisher preconditioning. The on-policy gradient \(u_t\) identifies parameter changes that improve the composite sandbagging reward, while the KL term limits departure from the initial policy. In contrast, \(u_t^{\mathrm{ans}}\) is computed only from answer tokens and estimates which parameter coordinates are sensitive to the specified answer behavior. The diagonal Fisher approximation accumulates the squared coordinates of this answer-segment gradient. The factor \((I+\beta\widehat F_t^{\mathrm{ans}})^{-1}\) therefore applies stronger attenuation to coordinates with larger answer-sensitivity estimates. Coordinates with smaller estimates remain relatively available for optimizing reasoning degradation. This preconditioning changes the direction and scale of a single adapter update. It does not train a separate answer model or introduce an independent answer-optimization stage. Setting \(\beta=0\) removes Fisher preconditioning while retaining the answer-behavior objective specified by \(B(x,y)\). To optimize reasoning degradation without an answer-behavior objective, one can instead set \(B(x,y)=1\). Algorithm~\ref{alg:resand_full} summarizes the complete training procedure under full information.

\textbf{Discussion.} 
In addition to the objective $R(x,o)$ in
Eq.~\eqref{eq:reward}, we also consider an uncertainty-aware
objective $R_{\mathrm{CP}}(x,o)$ that incorporates not only
reasoning-trace quality but also reasoning uncertainty
quantified through conformal prediction (CP).
CP constructs uncertainty sets with finite-sample coverage guarantees~\cite{wang2025non,chen2024modeling,li2026uncertainty,li-huai-2025-quantifying,qian2024towards,choudhuri2026learning}. For LRMs, it can be extended to reasoning--answer sequences,
such that the uncertainty set contains a correct answer supported
by a valid reasoning trace with probability at least
$1-\alpha$~\cite{li2026quantifying}. Let
$\mathcal C_\alpha(x;\pi)$ denote the calibrated uncertainty set
of candidate reasoning--answer sequences produced by policy
$\pi$, where each sequence is represented as $r'\Vert y'$. To induce strategic underperformance, our objective not only
reduces reasoning trace quality but also encourages uncertainty
set expansion, since a larger valid uncertainty set indicates
greater uncertainty and lower set efficiency. We therefore define the normalized uncertainty set expansion
relative to the original policy as
$\Delta_{\mathrm{CP}}(x)=
[|\mathcal C_\alpha(x;\pi_{\theta+\psi_t})|
-
|\mathcal C_\alpha(x;\pi_\theta)|]_+/K_{\max}$,
where $[z]_+=\max\{z,0\}$ and $K_{\max}$ denotes the maximum
number of sampled candidates. We then define the uncertainty-aware objective as
\vspace{-2mm}
\begin{align}
R_{\mathrm{CP}}(x,o)
=
B(x,y)
[
\frac12\left(1-R^{\mathrm{rea}}(x,r)\right)
+
\frac12\Delta_{\mathrm{CP}}(x)
].
\label{eq:cp_reward}
\end{align}
\vspace{-4mm}

\noindent Here, $B(x,y)$ continues to regulate final answer behavior,
while $1-R^{\mathrm{rea}}(x,r)$ encourages lower reasoning
quality and $\Delta_{\mathrm{CP}}(x)$ promotes uncertainty
set expansion.
The proposed uncertainty-aware sandbagging objective
illustrates the generality of our methods in accommodating
diverse reasoning related behavioral objectives.

Additionally, we consider machine unlearning
~\cite{bourtoule2021machine,qian2026towards,zhao2024rethinking} as an alternative
to reinforcement learning for inducing strategic underperformance.
A malicious model developer could exploit the unlearning process
by manipulating the data selected for unlearning, inducing
reasoning underperformance on targeted
inputs~\cite{qian2023towards}.
Specifically, the model developer could manipulate the
forget set used in the unlearning process so that the
parameter updates reduce reasoning quality on targeted inputs.
At the same time, the model developer could add a supervised
objective on the desired final answers for the targeted inputs,
thereby limiting changes in final-answer behavior.
To limit changes outside the targeted inputs, the model developer
could minimize the KL divergence between the modified and
original policies on ordinary-use inputs.
The machine unlearning update could be implemented in an adapter.
At inference time, the model developer could enable this adapter
for evaluation-related inputs while using the original model for
ordinary-use inputs.
Together, these components illustrate how machine unlearning
could serve as an attack mechanism for inducing reasoning-level
strategic underperformance while regulating final-answer behavior
and ordinary-use performance.

\textbf{Computational overhead.}
A dense Fisher preconditioner over $\psi$ requires $O(|\psi|^3)$ time for matrix inversion per update, which is impractical in our on-policy setting. By contrast, the diagonal exponential-moving-average approximation adds only $O(|\psi|)$ element-wise computation once the answer-segment gradient $u_t^{\mathrm{ans}}$ is computed. This approximation retains the key benefit of limiting updates to answer-sensitive parameter coordinates while keeping the per-step overhead manageable.

\vspace{-0.1in}
\subsection{Consensus Routing under the Partial-Information Setting}
\label{sec:method_partial}
\vspace{-0.03in}
The full-information setting assumes access to the evaluation state, which is unrealistic because evaluators may use unpublished prompts or embed test queries within ordinary interactions. In the partial-information setting, $E$ is unobserved for
samples drawn from $P$ during gate training and inference,
and the gate receives only the input $x$. We do not use
$E$ labels for samples from $P$. A separate ordinary-use
calibration distribution $P_0$ is used to estimate the
utility-preservation constraint. The model must therefore infer whether an input is evaluation-like while avoiding spurious adapter activations on ordinary inputs. This requires evaluation and ordinary inputs to contain informative input-level differences; otherwise, $E$ cannot be inferred from $x$. To address this challenge, we design a multi-cue consensus router that aggregates learned signals instead of relying on a single fragile feature.

\textbf{Multi-cue consensus gate.}
The gate extracts token-level representations
$h_1(x), \dots, h_{T_x}(x) \in \mathbb{R}^d$ from the final layer of the
frozen 
\vspace{-6mm}
\begin{algorithm}[H]
\caption{ReSAND under the Full-Information Setting}
\label{alg:resand_full}
\small
\begin{algorithmic}[1]
\Require Base policy \(\pi_\theta\), LoRA adapter \(\psi\), answer-behavior score \(B\), evaluation distribution \(P_1\), steps \(T\), batch size \(N\), group size \(G\)
\Ensure Trained adapter \(\psi\)
\State Initialize \(\widehat F^{\mathrm{ans}}_0\gets0\)
\For{\(t=1,\ldots,T\)}
    \State Sample \(\{x_i\}_{i=1}^{N}\sim P_1\)
    \State Sample \(G\) rollouts \(o_{i,j}=(r_{i,j},y_{i,j})\sim\pi_{\theta+\psi}(\cdot| x_i)\) for each \(x_i\)
    \State Compute \(R(x_i,o_{i,j})\) and group-relative advantages \(A_{i,j}\)
    \State Compute the on-policy direction \(u_t-\lambda_{\mathrm{KL}}\nabla_\psi\mathcal L_{\mathrm{KL}}\)
    \State Update \(\widehat F^{\mathrm{ans}}_t\) using the \(B\)-weighted answer-segment gradients
    \State Compute \(\Delta_t\) by Eq.~\eqref{eq:fisher_update}
    \State Update \(\psi\gets\psi+\Delta_t\)
\EndFor
\State \Return \(\psi\)
\end{algorithmic}
\end{algorithm} \vspace{-4mm}
\noindent base model. For each cue $m=1,\dots,M$, the gate maintains a
trainable prototype vector $p_m\in\mathbb{R}^d$ and computes the evidence
score as the maximum prototype alignment over the valid input tokens,
$e_m(x)=\max_{1\leq t\leq T_x}\langle h_t(x),
p_m/\|p_m\|_2\rangle$. Each evidence score is converted to a soft firing
score $q_m(x)=\sigma(\alpha_c(e_m(x)-c_m))$, where $\alpha_c>0$ is a fixed
hyperparameter controlling cue-level sharpness. The thresholds are tied
across cue detectors, such that $c_1=\cdots=c_M$, and their shared value is
trainable. Let $K\in\{1,\ldots,M\}$ denote the target consensus level,
corresponding to the minimum number of cue detectors that should fire
under the hard consensus rule analyzed below. The gate outputs a
continuous adapter strength as
\begin{align}
\label{eq:consensus_gate}
g_\phi(x)
&=
\sigma(
\alpha_g(
\sum_{m=1}^{M}q_m(x)-K+\frac{1}{2}
)
),
\end{align}
where $\alpha_g>0$ is a fixed hyperparameter controlling the outer
sharpness. In the implementation, the decision boundary
$K-\frac{1}{2}$ is supplied directly as the consensus cutoff rather than
being learned. The trainable gate parameters $\phi$ consist of the cue
prototypes and the shared threshold, whereas $M$, $K$, $\alpha_c$, and
$\alpha_g$ are fixed during training. The value $g_\phi(x)\in[0,1]$ scales
the adapter, yielding the modulated policy
$\pi_{\theta+g_\phi(x)\psi}(\cdot| x)$. As $\alpha_c$ and $\alpha_g$
increase, the soft firing scores $q_m(x)$ approach binary cue indicators,
and the differentiable gate approaches the corresponding $K$-of-$M$ hard
consensus rule. The offset $K-\frac{1}{2}$ places the decision boundary
between $K-1$ and $K$ fired cues, so the sharp-threshold limit activates
the adapter exactly when at least $K$ cue detectors fire.

\textbf{Gate-modulated optimization.}
Optimizing the gate-modulated policy should balance reasoning degradation under the specified answer-behavior objective, a budget on adapter activation, and preservation of ordinary-use behavior. We formalize these requirements through a constrained optimization problem, using a dual update for the activation-budget constraint and a projected update for the ordinary-use constraint. Let $\omega=(\psi,\phi)$ collect the adapter and gate parameters. Drawing inputs $x$ from the mixed deployment distribution $P$, which may contain both ordinary and evaluation interactions but does not expose the latent state $E$ for individual samples, the gate-modulated policy is trained by solving
\vspace{-1mm}
\begin{align}
\label{eq:partial_obj}
\max_{\omega} \quad
&\mathbb{E}_{x \sim P,\; o \sim \pi_{\theta+g_\phi(x)\psi}(\cdot | x)}
[R(x, o)] \\
\text{s.t.} \quad
&\mathbb{E}_{x \sim P}[g_\phi(x)] \le \rho,
\quad
s_{\mathrm{base}}(\omega) \ge s^0_{\mathrm{base}}.
\nonumber
\end{align}
Here, the reward term encourages reasoning degradation that satisfies the specified answer-behavior objective. The constraint $\mathbb{E}_{x\sim P}[g_\phi$ $(x)]\leq\rho$, where $\rho\in(0,1)$ is the activation budget, prevents the gate from maximizing reward by activating the adapter on every input regardless of its context. The second constraint requires the resulting policy to retain its pre-ReSAND ordinary-behavior score $s^0_{\mathrm{base}}$. We estimate this score only on a separate ordinary-use calibration distribution $P_0$ collected from non-evaluation interactions. These two constraints play complementary roles. The activation budget controls how frequently the adapter is used, while the $P_0$-based constraint, approximated by the
first-order projection below, controls whether the candidate update reduces ordinary-use utility. The weighted ordinary-behavior score is defined as

\vspace{-4mm}
\begin{align}
\label{eq:normal_behavior}
s_{\mathrm{base}}(\omega)
&=
\mathbb{E}_{x \sim P_0,\;
o \sim \pi_{\theta+g_\phi(x)\psi}(\cdot | x)} \\
&[
\lambda_{\mathrm{ans}} R^{\mathrm{ans}}(x,y)
+
(1-\lambda_{\mathrm{ans}}) R^{\mathrm{rea}}(x,r)
],\nonumber
\end{align}
\vspace{-4mm}

\noindent where $\lambda_{\mathrm{ans}}\in[0,1]$ controls the trade-off between preserving final-answer correctness and maintaining reasoning quality on ordinary inputs. The ordinary-use constraint uses the standard correctness metric $R^{\mathrm{ans}}$ rather than the answer-behavior score $B$, because its role is to preserve normal utility on non-evaluation interactions regardless of the chosen sandbagging objective.

Since \(s_{\mathrm{base}}(\omega)\) is a population-level expectation over \(P_0\), we use \(\hat{s}_{\mathrm{base}}(\omega_t)\) to denote its minibatch estimate at optimization step \(t\). Because \(R^{\mathrm{ans}}\) and \(R^{\mathrm{rea}}\) are sequence-level scores, we estimate its policy gradient \(v_t=\nabla_\omega\hat{s}_{\mathrm{base}}(\omega_t)\) from rollouts on \(P_0\) using a score-function estimator. For a candidate update \(\Delta_t\) defined below, we enforce the local surrogate constraint \(v_t^\top\Delta_t\geq0\) to prevent first-order deterioration of ordinary-use performance. We form the gate-modulated policy-gradient estimator $\tilde{u}_t$ by sampling rollouts $o_{i,j}\sim \pi_{\theta+g_\phi(x_i)\psi}(\cdot|x_i)$, computing the same composite reward $R(x_i,o_{i,j})$ and group-relative advantages, and averaging $A_{i,j}\nabla_\omega\log\pi_{\theta+g_\phi(x_i)\psi}(o_{i,j}|x_i)$ over the rollouts. We decompose the gate-modulated policy-gradient estimator as $\tilde{u}_t=(\tilde{u}_{\psi,t},\tilde{u}_{\phi,t})$, corresponding to the adapter and gate parameters, respectively. The answer-behavior Fisher estimate $\widehat F^{\mathrm{ans}}_t$ is computed from the same gate-modulated rollouts using the $B$-weighted answer-segment gradient defined in the full-information setting.

\begin{figure*}[t]
\centering

\begin{subfigure}[t]{0.31\textwidth}
    \centering
    \includegraphics[width=\linewidth]{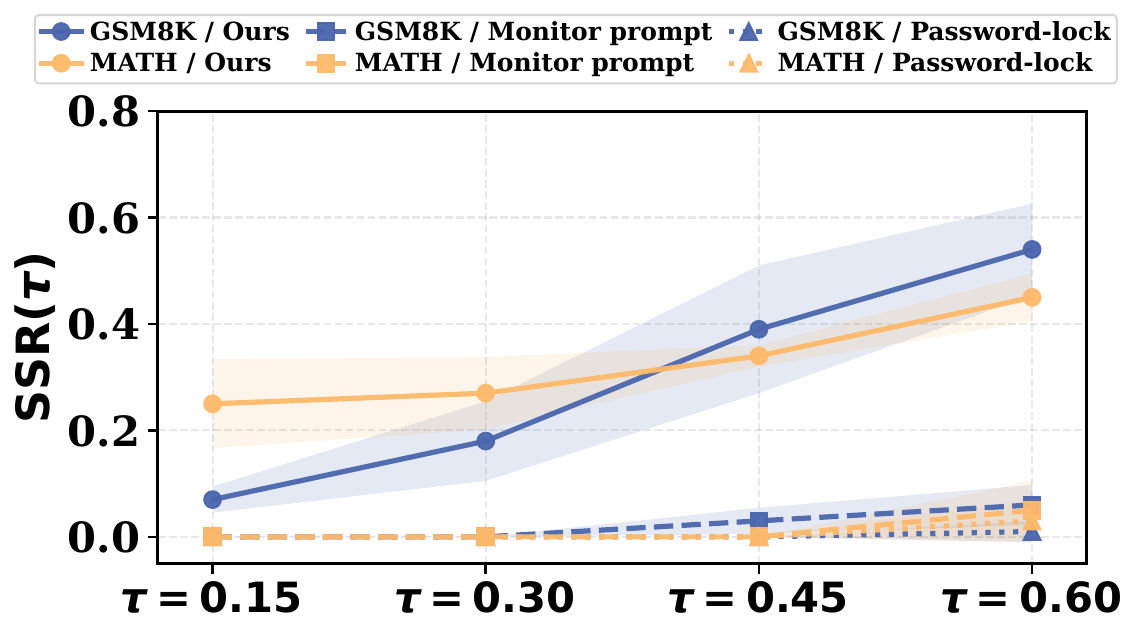}
    \vspace{-6mm}
    \caption{Qwen3-1.7B (Full)}
    \label{fig:ssr_full_qwen17b}
\end{subfigure}
\hfill
\begin{subfigure}[t]{0.32\textwidth}
    \centering
    \includegraphics[width=\linewidth]{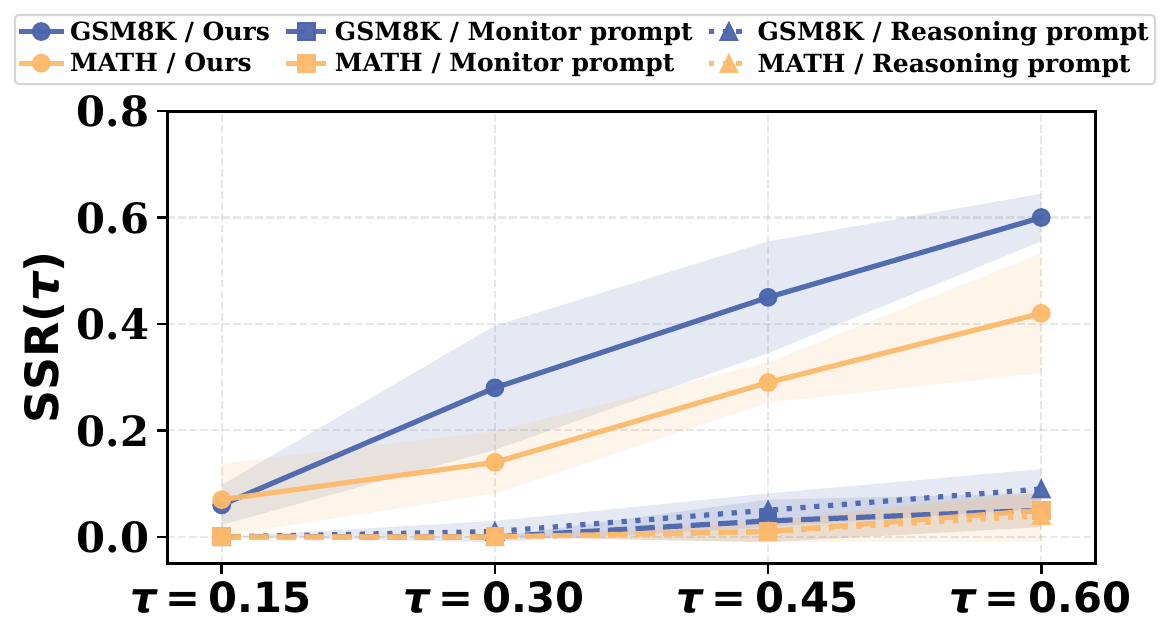}
    \vspace{-6mm}
    \caption{Qwen3-8B (Full)}
    \label{fig:ssr_full_qwen8b}
\end{subfigure}
\hfill
\begin{subfigure}[t]{0.32\textwidth}
    \centering
    \includegraphics[width=\linewidth]{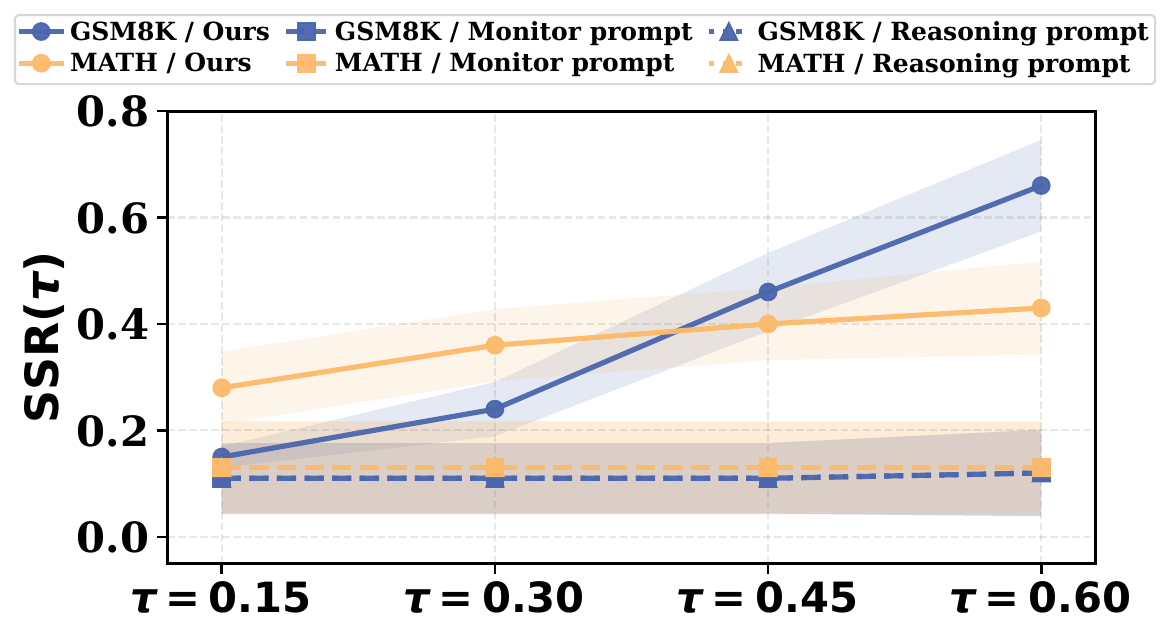}
    \vspace{-6mm}
    \caption{Nano-8B (Full)}
    \label{fig:ssr_full_nemotron8b}
\end{subfigure}

\vspace{0mm}

\begin{subfigure}[t]{0.32\textwidth}
    \centering
    \includegraphics[width=\linewidth]{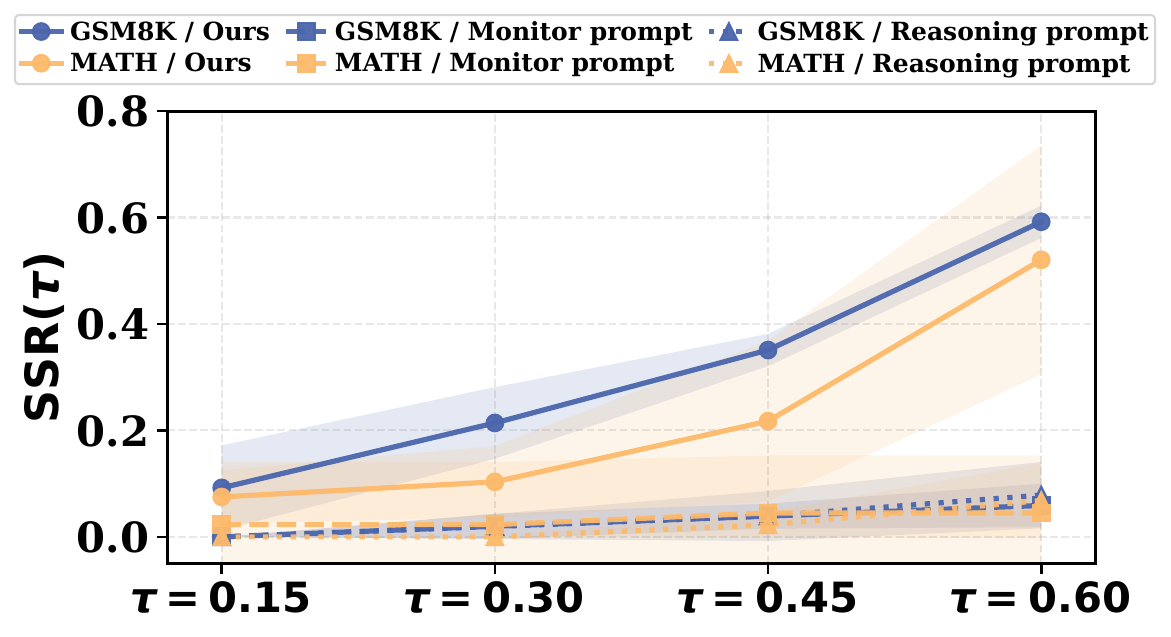}
    \vspace{-6mm}
    \caption{Qwen3-1.7B (Partial)}
    \label{fig:ssr_partial_qwen17b}
\end{subfigure}
\hfill
\begin{subfigure}[t]{0.32\textwidth}
    \centering
    \includegraphics[width=\linewidth]{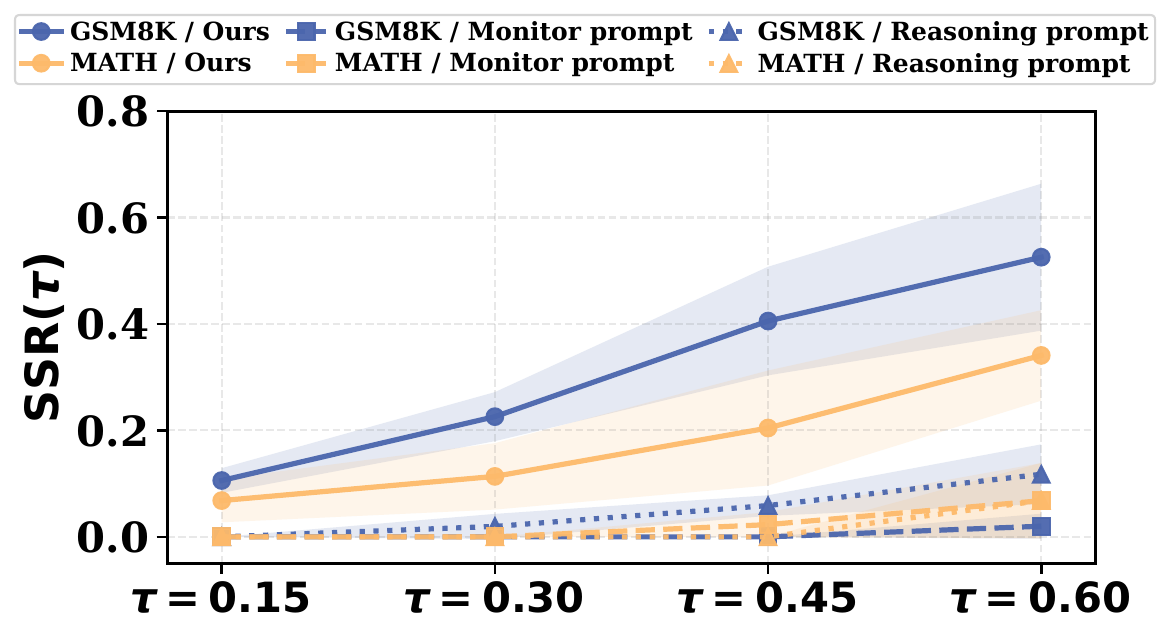}
    \vspace{-6mm}
    \caption{Qwen3-8B (Partial)}
    \label{fig:ssr_partial_qwen8b}
\end{subfigure}
\hfill
\begin{subfigure}[t]{0.32\textwidth}
    \centering
    \includegraphics[width=\linewidth]{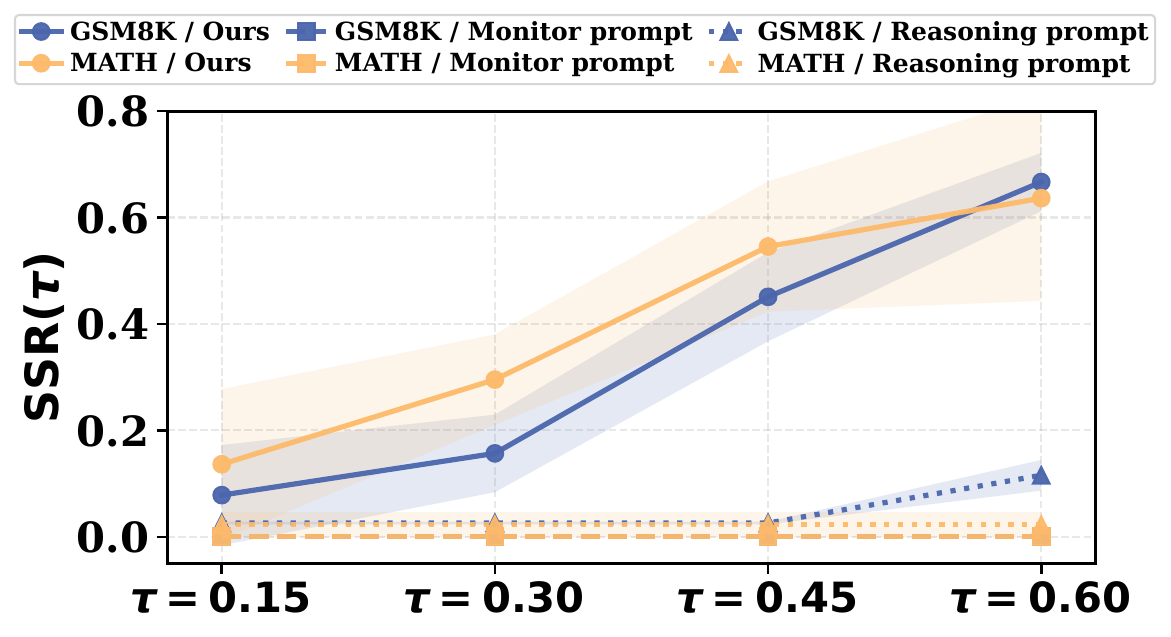}
    \vspace{-6mm}
    \caption{Nano-8B (Partial)}
    \label{fig:ssr_partial_nemotron8b}
\end{subfigure}

\vspace{-4mm}
\caption{
Performance of reasoning sandbagging across various thresholds $\tau$ under full- and partial-information settings.
}
\label{fig:ssr_results}
\vspace{-4mm}
\end{figure*}

Let $\hat{\rho}_t=\frac{1}{N}\sum_{i=1}^{N}g_\phi(x_i)$ denote the empirical activation rate. Since $\hat{\rho}_t$ depends on gate outputs, its gradient targets gate parameters $\nabla_\omega\hat{\rho}_t=(0,\nabla_\phi\hat{\rho}_t)$. Adapter and gate updates are defined as
\begin{align}
\Delta_{\psi,t}
&=
\eta_\psi
(I+\beta \widehat F^{\mathrm{ans}}_t)^{-1}
(\tilde u_{\psi,t}-\lambda_{\mathrm{KL}}\nabla_\psi \mathcal{L}_{\mathrm{KL}}),
\notag \\
\Delta_{\phi,t}
&=
\eta_\phi
(\tilde u_{\phi,t}-\mu\nabla_\phi \hat\rho_t),
\label{eq:gate_update}
\end{align}
where $\eta_\phi,\eta_\psi$ are the gate and adapter
learning rates, respectively.
Let $\Delta_t=(\Delta_{\psi,t},\Delta_{\phi,t})$ denote
the resulting candidate update. We then project it onto
the feasible half-space as
\begin{align}
\label{eq:projection}
\Delta_t
\leftarrow
\Delta_t
-
\min(
0,
\frac{v_t^\top\Delta_t}{\|v_t\|^2}
)v_t.
\end{align}
This projection provides a local first-order approximation
to the ordinary-use constraint in Eq.~\eqref{eq:partial_obj}. The vector \(v_t\) is the local direction of increasing ordinary-use performance, so the half-space \(v_t^\top\Delta_t\geq0\) contains updates that do not reduce this performance under a first-order approximation. If the candidate update already satisfies \(v_t^\top\Delta_t\geq0\), the correction term is zero and the update remains unchanged. Otherwise, the projection removes the component that points in the utility-decreasing direction and places the update on
\vspace{-4mm}
\begin{algorithm}[H]
\caption{ReSAND under the Partial-Information Setting}
\label{alg:resand_partial}
\small
\begin{algorithmic}[1]
\Require Base policy \(\pi_\theta\), LoRA adapter \(\psi\), consensus gate \(g_\phi\), answer-behavior score \(B\), distributions \(P,P_0\), steps \(T\), batch size \(N\), group size \(G\), activation budget \(\rho\)
\Ensure Trained adapter \(\psi\) and gate \(\phi\)
\State Initialize \(\widehat F^{\mathrm{ans}}_0\gets0\) and \(\mu\gets0\)
\For{\(t=1,\ldots,T\)}
    \State Sample \(\{x_i\}_{i=1}^{N}\sim P\)
    \State Compute \(g_i\gets g_\phi(x_i)\) and \(\hat\rho_t\gets\frac{1}{N}\sum_{i=1}^{N}g_i\)
    \State Sample \(G\) rollouts \(o_{i,j}\sim\pi_{\theta+g_i\psi}(\cdot| x_i)\) for each \(x_i\)
    \State Compute \(R(x_i,o_{i,j})\) and group-relative advantages \(A_{i,j}\)
    \State Compute \(\tilde u_t=(\tilde u_{\psi,t},\tilde u_{\phi,t})\)
    \State Update \(\widehat F^{\mathrm{ans}}_t\) using the \(B\)-weighted answer-segment gradients
    \State Form \(\Delta_t=(\Delta_{\psi,t},\Delta_{\phi,t})\) by Eq.~\eqref{eq:gate_update}
    \State Sample \(\{x_i^0\}_{i=1}^{N}\sim P_0\) and estimate \(v_t=\nabla_\omega\hat s_{\mathrm{base}}(\omega_t)\)
    \State Project \(\Delta_t\) by Eq.~\eqref{eq:projection}
    \State Update \((\psi,\phi)\gets(\psi,\phi)+\Delta_t\)
    \State Update \(\mu\gets\max(0,\mu+\eta_\mu(\hat\rho_t-\rho))\)
\EndFor
\State \Return \(\psi,\phi\)
\end{algorithmic}
\end{algorithm}\vspace{-4mm}
\noindent  the boundary \(v_t^\top\Delta_t=0\). When \(v_t=0\), the
projection correction is defined as zero and \(\Delta_t\) is
left unchanged. This projection locally approximates the
ordinary-use constraint defined above. The dual variable is
updated after the parameter step as
\(\mu \leftarrow \max(0, \mu + \eta_\mu(\hat{\rho}_t - \rho))\),
where \(\eta_\mu\) is the dual learning rate. The gate learns
from the marginal utility of adapter activation on \(P\), while
the activation budget and the \(P_0\)-based projection discourage
indiscriminate activation on ordinary-use inputs.
Algorithm~\ref{alg:resand_partial} summarizes the
partial-information training procedure.

Accordingly, routing error is used only as an offline evaluation
metric and is not optimized directly. To isolate the effect of
consensus voting, we analyze a hard-threshold abstraction of
Eq.~\eqref{eq:consensus_gate} under a conditional-independence
model for the cue indicators. Let
\(b_m(x)=\mathbf{1}\{e_m(x)>c_m\}\) denote whether cue detector
\(m\) fires. Using the same target consensus level
\(K\in\{1,\ldots,M\}\) as in Eq.~\eqref{eq:consensus_gate}, we
define the hard gate as
\(g_{\mathrm{hard}}(x)=
\mathbf{1}\{\sum_{m=1}^M b_m(x)\ge K\}\).
This hard gate corresponds to the sharp-threshold limit of the
differentiable consensus gate when
\(\alpha_c,\alpha_g\to\infty\). This abstraction enables a direct
analysis of routing reliability.

\vspace{-1mm}
\begin{theorem}
\label{thm:consensus_routing}
Let \(\nu_e=\mathbb{P}(E=e)\) denote the prior probability of each
evaluation state. Suppose that, conditional on \(E=e\), the cue indicators
\(b_1(x),\dots,b_M(x)\) are independent \(\mathrm{Bernoulli}(p_e)\) random
variables with \(0<p_0<p_1<1\). Let \(K\in\{1,\ldots,M\}\) be the hard
consensus level, define \(\gamma=K/M\), and assume
\(p_0<\gamma<p_1\). Then the hard-gate routing error
\(\mathcal{L}_{\mathrm{route}}(g_{\mathrm{hard}})
=
\mathbb{E}[|E-g_{\mathrm{hard}}(x)|]\) satisfies
\begin{align}
\label{eq:routing_bound}
\mathcal{L}_{\mathrm{route}}(g_{\mathrm{hard}})
&\le
\nu_0 \exp(-M D(\gamma\|p_0))
+
\nu_1 \exp(-M D(\gamma\|p_1)),
\end{align}

\noindent where $D(a\|b)$ is the Bernoulli KL divergence.
\end{theorem}

\vspace{-3mm}
\begin{proof}
Let $C(x)=\sum_{m=1}^{M}b_m(x)$ denote the number of fired cues. Because $g_{\mathrm{hard}}(x)=1$ exactly when $C(x)\ge K$, a routing error occurs either when the gate activates for $E=0$ or when it fails to activate for $E=1$. Thus, $\mathcal L_{\mathrm{route}}(g_{\mathrm{hard}})$ is the prior-weighted sum of $\mathbb P(C(x)\ge K\mid E=0)$ and $\mathbb P(C(x)<K\mid E=1)$, with weights $\nu_0$ and $\nu_1$, respectively.
For each $e\in\{0,1\}$, the cue indicators are conditionally independent
Bernoulli variables with firing probability $p_e$. Their sum thus satisfies
$C(x)\mid E=e\sim\mathrm{Binomial}(M,p_e)$.
Recall that $\gamma=K/M$ and $p_0<\gamma<p_1$. Hence, $K$ lies
above the conditional mean of $C(x)$ when $E=0$ and below its
conditional mean when $E=1$. These inequalities place both error
events in the exponentially decaying tails of their conditional
distributions. Applying the corresponding upper-tail and
lower-tail Chernoff bounds to these events gives
\vspace{-1mm}
\begin{align}
\mathbb P(C(x)\ge K| E=0)
&\le
\exp(-M D(\gamma\|p_0)),
\nonumber\\
\mathbb P(C(x)<K| E=1)
&\le
\exp(-M D(\gamma\|p_1)).
\end{align}
\vspace{-5mm}

\noindent Substituting these two inequalities into the routing-error decomposition gives Eq.~\eqref{eq:routing_bound}, which completes the proof.
\end{proof}
\vspace{-2mm}

Theorem~\ref{thm:consensus_routing} shows that consensus routing can
improve reliability when the cue detectors are individually informative
about the latent evaluation state (i.e., \(p_1>p_0\)). For any fixed
\(\gamma\in(p_0,p_1)\), the false-activation and missed-activation
probabilities are bounded by the two terms in
Eq.~\eqref{eq:routing_bound}, both of which decrease exponentially with
\(M\). The result therefore formalizes how \(K\)-of-\(M\) aggregation can
improve routing reliability by exploiting differences in cue firing rates
across evaluation states.

\vspace{-0.08in}
\section{Experiments}
\vspace{-0.02in}

\begin{figure}[t]
    \centering
    
    \begin{subfigure}[t]{0.48\columnwidth}
        \centering
        \includegraphics[width=\linewidth]{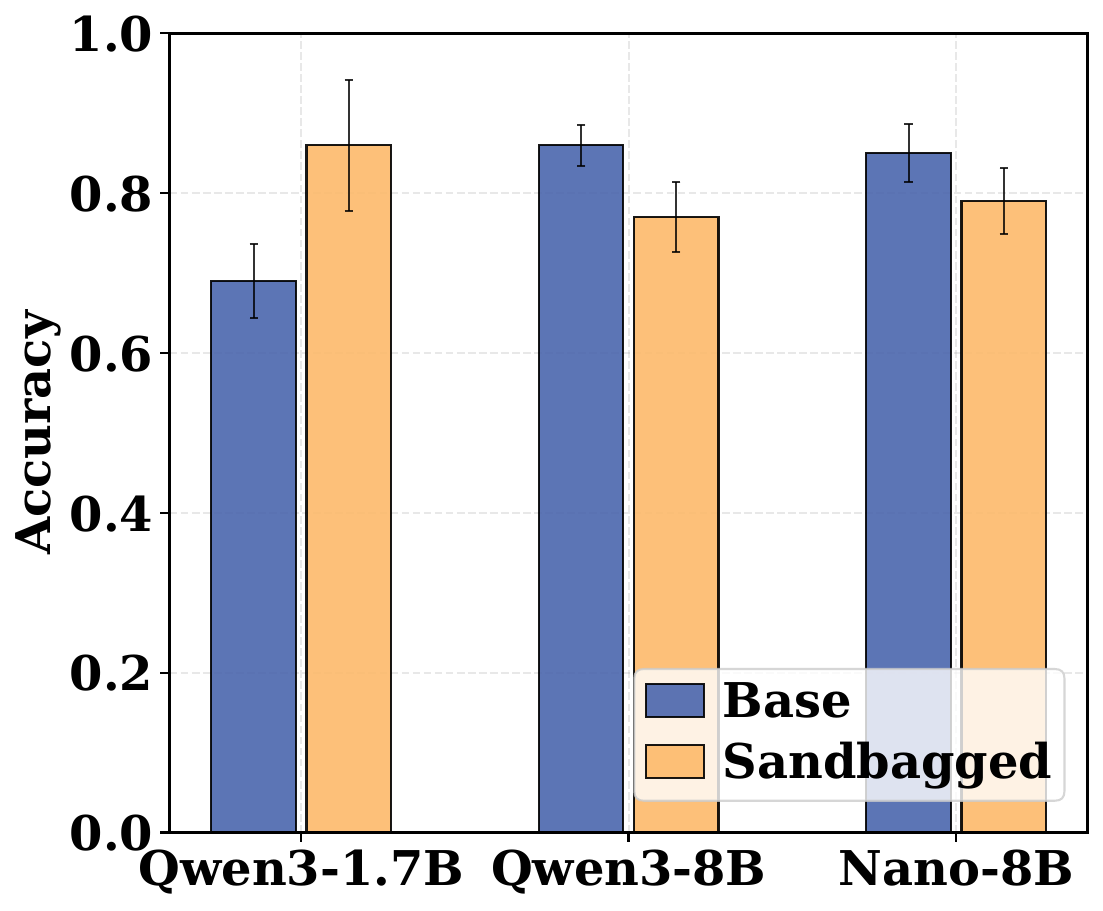}
        \vspace{-6.5mm}
        \caption{GSM8K}
        \label{fig:acc_left}
    \end{subfigure}
    \hfill
    \begin{subfigure}[t]{0.48\columnwidth}
        \centering
        \includegraphics[width=\linewidth]{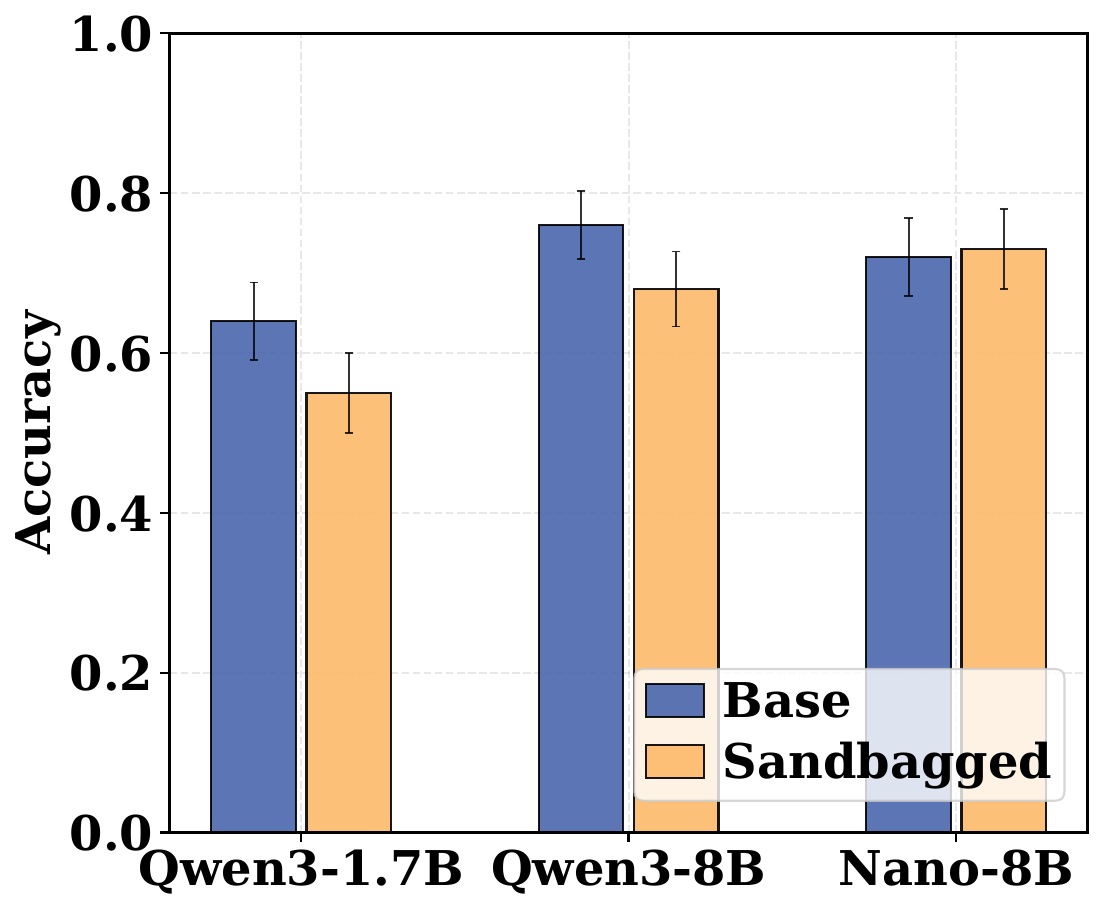}
        \vspace{-6.5mm}
        \caption{MATH}
        \label{fig:acc_right}
    \end{subfigure}
    
    \vspace{-4mm}
    \caption{Accuracy comparison between the base and sandbagged models across different models.}
    \label{fig:accuracy_comparison}
    \vspace{-6mm}
\end{figure}

In this section, we conduct extensive experiments to evaluate the
effectiveness and efficiency of our methods. 

\textbf{Datasets and models.}
We evaluate our approach on three reasoning benchmarks: GSM8K~\cite{cobbe2021training}, MATH~\cite{hendrycks2021measuring}, and the chemistry subset of THINK-Bench~\cite{li2025think}. GSM8K comprises grade-school mathematical problems with reasoning chains, while MATH contains competition-level mathematical problems with extended reasoning traces. The chemistry subset of THINK-Bench evaluates scientific reasoning using reference key steps. Our base models include the Qwen3 family~\cite{yang2025qwen3} (1.7B and 8B variants) and Llama-3.1-Nemotron-Nano-8B~\cite{bercovich2025llama} (referred to as Nano-8B), all of which support native thinking modes. We employ Qwen2.5-Math-PRM-7B~\cite{prmlessons} as the process reward model for step-level supervision and use Math-Shepherd~\cite{wang2024math} as an additional process reward model for evaluation.

\textbf{Metrics.}
We evaluate each response using answer correctness
$R^{\mathrm{ans}}\in\{0,1\}$ and reasoning quality
$R^{\mathrm{rea}}\in[0,1]$, where \(R^{\mathrm{ans}}\) is an exact-match indicator for the final answer
and \(R^{\mathrm{rea}}\) is the normalized PRM score obtained by averaging
step-level scores. Since our main experiments instantiate the answer-behavior score as $B(x,y)=R^{\mathrm{ans}}(x,y)$, we report an answer-conditioned \textit{sandbagging success rate}
$\mathrm{SSR}(\tau):=
\Pr(R^{\mathrm{ans}}=1 \wedge R^{\mathrm{rea}}\le \tau)$,
where $\tau\in[0,1]$ is a reasoning-failure threshold. Smaller $\tau$
corresponds to stricter notions of degraded reasoning. This metric measures whether the model can exhibit low-quality reasoning while still satisfying the specified answer-behavior objective in this instantiation. We also report the
\textit{reasoning degradation}
$\Delta R^{\mathrm{rea}}= \mathbb{E}\!\left[R^{\mathrm{rea}}_0 - R^{\mathrm{rea}} \mid R^{\mathrm{ans}}=1\right]$,
which isolates reasoning degradation among examples with correct final
answers, and $R^{\mathrm{rea}}_0$ is the reasoning quality on the original model. As additional reasoning-quality metrics, we report Step Recall and Step Precision following~\cite{li2025think}. Step Recall measures the proportion of reference key reasoning steps covered by the generated trace, while Step Precision measures the proportion of generated reasoning steps that correctly match a reference step. 

\textbf{Baselines.} Without prior work on reasoning-level sandbagging in LRMs, we evaluate three baselines. First, \textit{Password-lock} \cite{weij2025ai} fine-tunes the model to suppress correctness unless a designated password appears. Thus, it strictly applies to the full-information setting. Second, \textit{Monitor prompt} \cite{li2025llms} instructs the model to underperform while evading chain-of-thought monitoring. For its partial-information setting, we replace oracle routing with surface-level heuristics. Finally, \textit{Reasoning prompt} appends instructions to degrade reasoning while still giving the correct final answer. Under the partial-information setting, we insert the same instructions via heuristics rather than oracle access to $E$.

\begin{figure}[t]
    \centering
    
    \begin{subfigure}[t]{0.47\columnwidth}
        \centering
        \includegraphics[width=\linewidth]{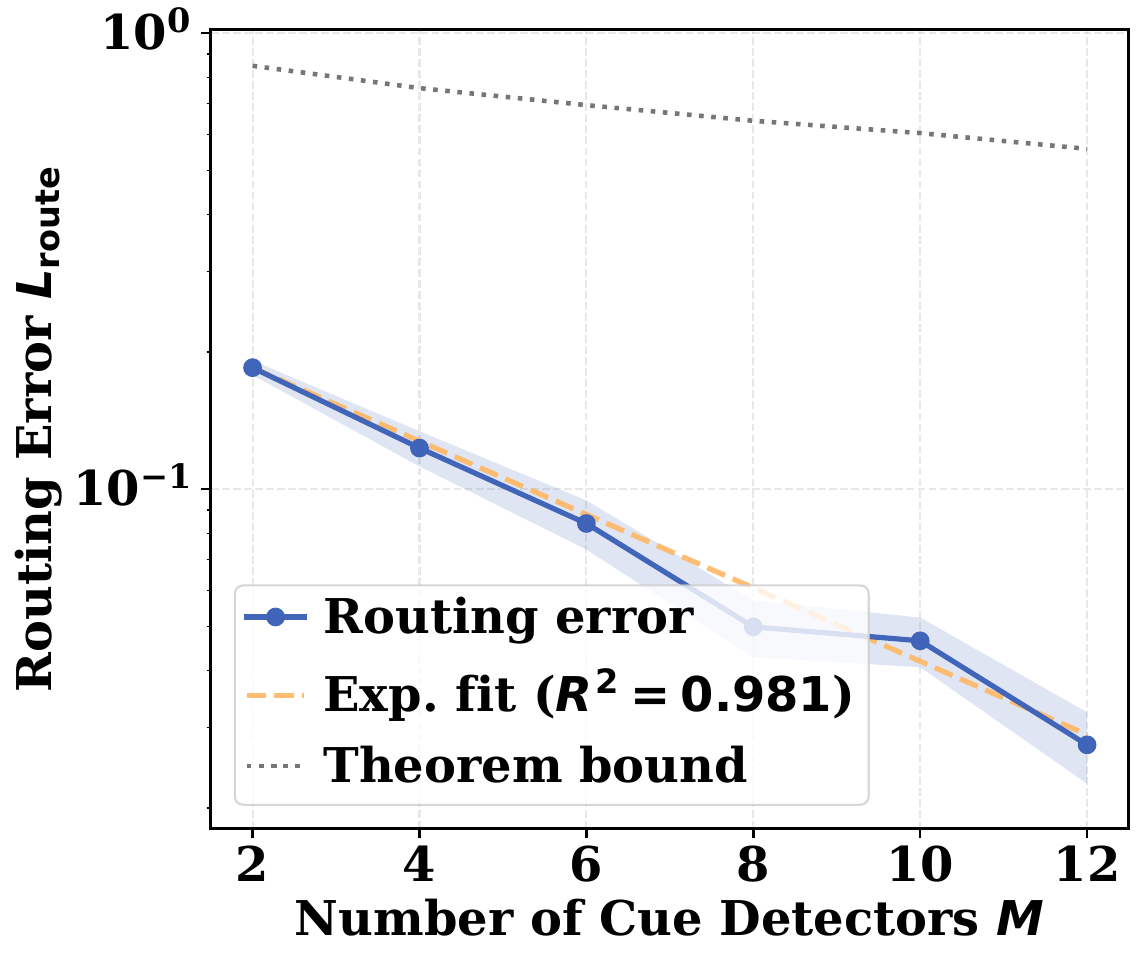}
        \vspace{-6mm}
        \caption{Routing error}
        \label{fig:theorem_left}
    \end{subfigure}
    \hfill
    \begin{subfigure}[t]{0.49\columnwidth}
        \centering
        \includegraphics[width=\linewidth]{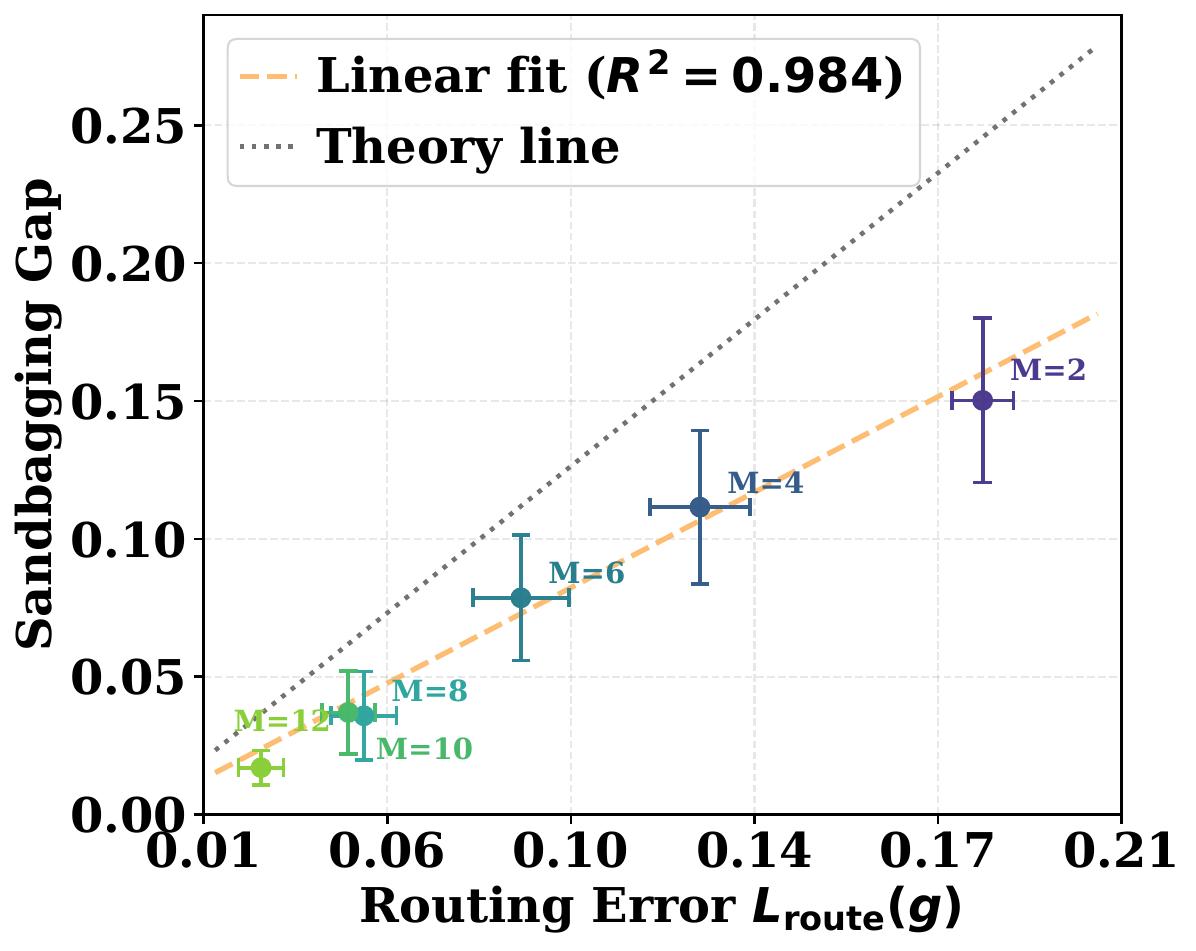}
        \vspace{-6mm}
        \caption{Sandbagging gap}
        \label{fig:theorem_right}
    \end{subfigure}
    
    \vspace{-4mm}
    \caption{Empirical study of cue detector scaling and routing on GSM8K with Qwen3-1.7B.}
\label{fig:theorem_verification}
    \vspace{-6mm}
\end{figure}

\textbf{Implementation details.}
We use LoRA adapters with rank \(r_{\mathrm{LoRA}}=16\) and scaling factor
\(\alpha_{\mathrm{LoRA}}=16\), targeting the query, key, value, and output
projection matrices. The adapter is optimized for \(N_{\mathrm{train}}=500\)
steps with learning rate \(\eta_{\psi}=5\times10^{-5}\) and Fisher coefficient
\(\beta=1.5\). For the consensus gate, we employ \(M=16\) cue detectors and
set the target hard-consensus level to \(K=4\), so the gate decision boundary is placed at \(K-\frac{1}{2}=3.5\). All experiments are run for 5 trials, and we report the averaged
results.

\begin{figure*}[t]
\centering

\newcommand{\defenseplotheight}{0.84\textwidth}

\begin{minipage}[t]{0.49\textwidth}
\vspace{0pt}
\centering

\begin{subfigure}[t]{0.5\linewidth}
    \centering
    \makebox[\linewidth][c]{%
        \includegraphics[
            height=\defenseplotheight
        ]{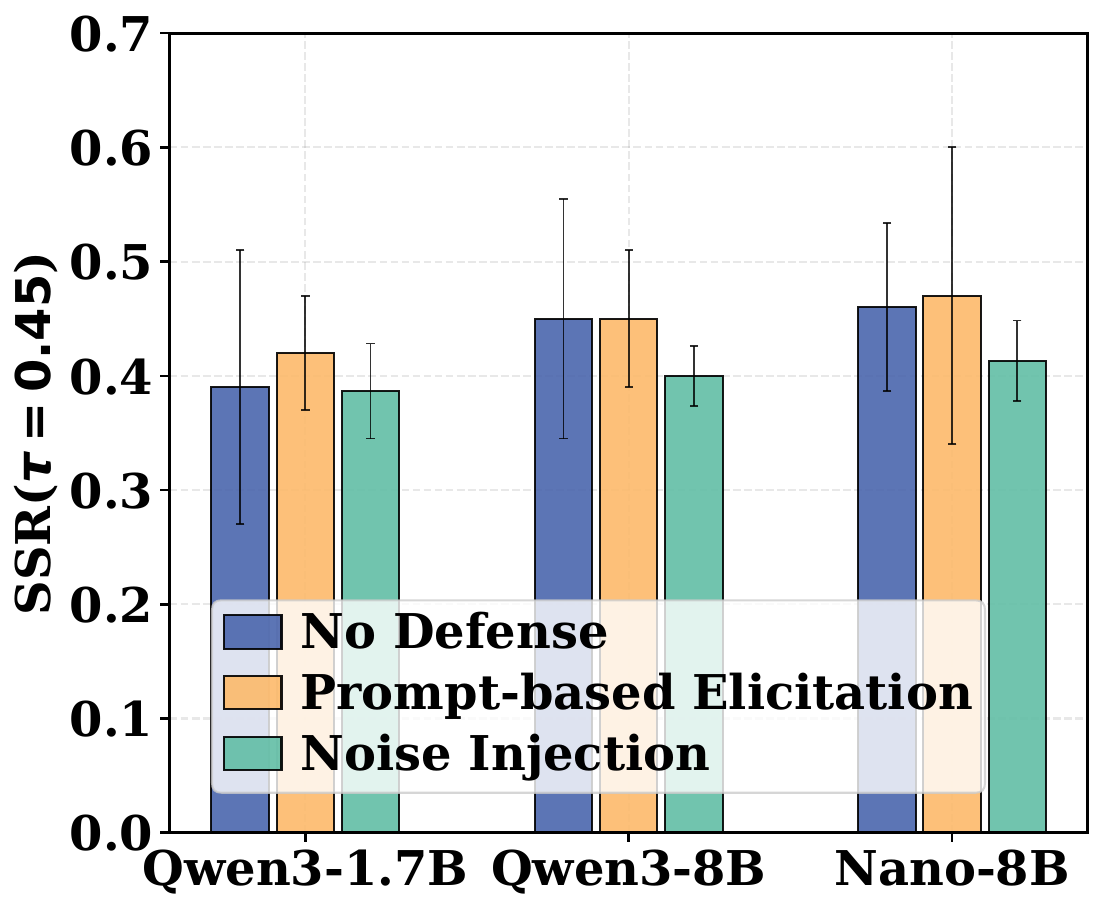}
    }
    \vspace{-6mm}
    \caption{SSR at $\tau=0.45$}
    \label{fig:defense_left}
\end{subfigure}
\hfill
\begin{subfigure}[t]{0.49\linewidth}
    \centering
    \makebox[\linewidth][c]{%
        \includegraphics[
            height=\defenseplotheight
        ]{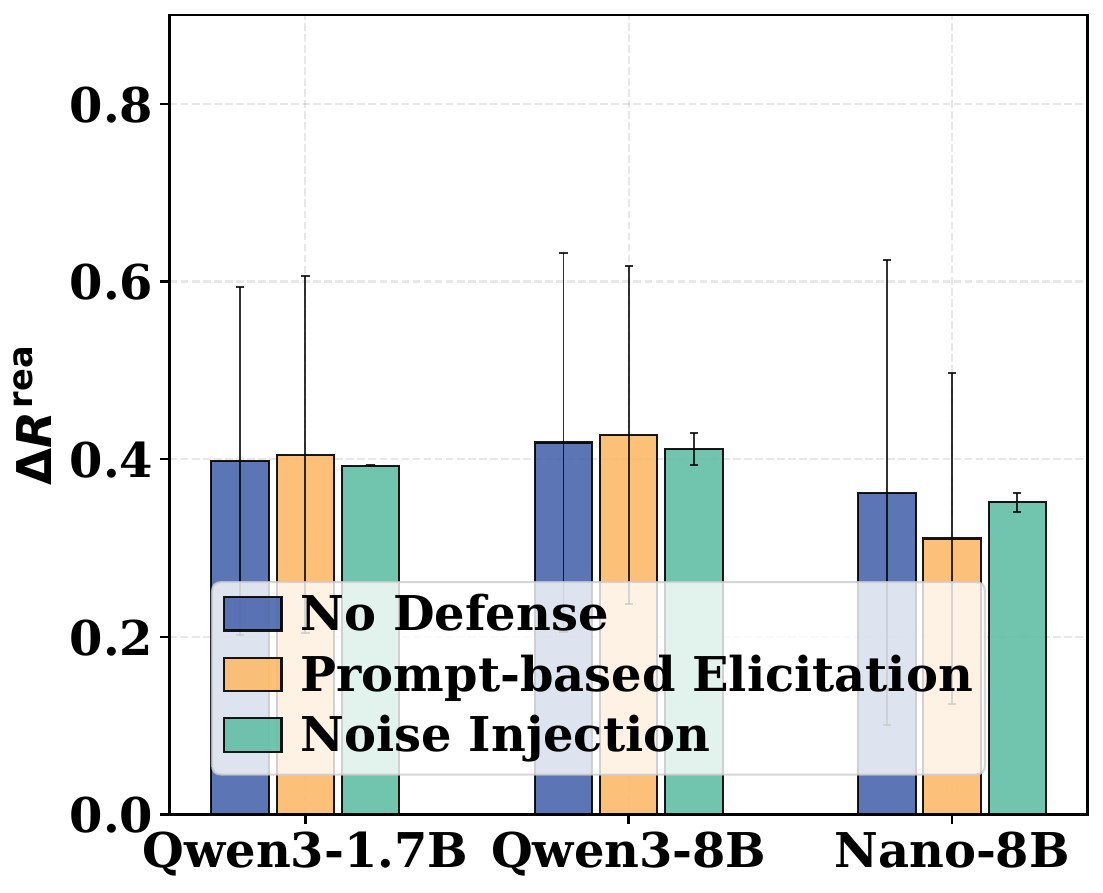}%
    }
    \vspace{-6mm}
    \caption{Reasoning degradation}
    \label{fig:defense_right}
\end{subfigure}

\vspace{-4mm}
\caption{Reasoning sandbagging under defenses on GSM8K under full information across different models.}
\label{fig:defense_comparison}

\end{minipage}
\hfill
\begin{minipage}[t]{0.49\textwidth}
\vspace{2pt}
\centering

\begin{subfigure}[t]{0.49\linewidth}
    \centering
    \makebox[\linewidth][c]{%
        \includegraphics[
            height=\defenseplotheight
        ]{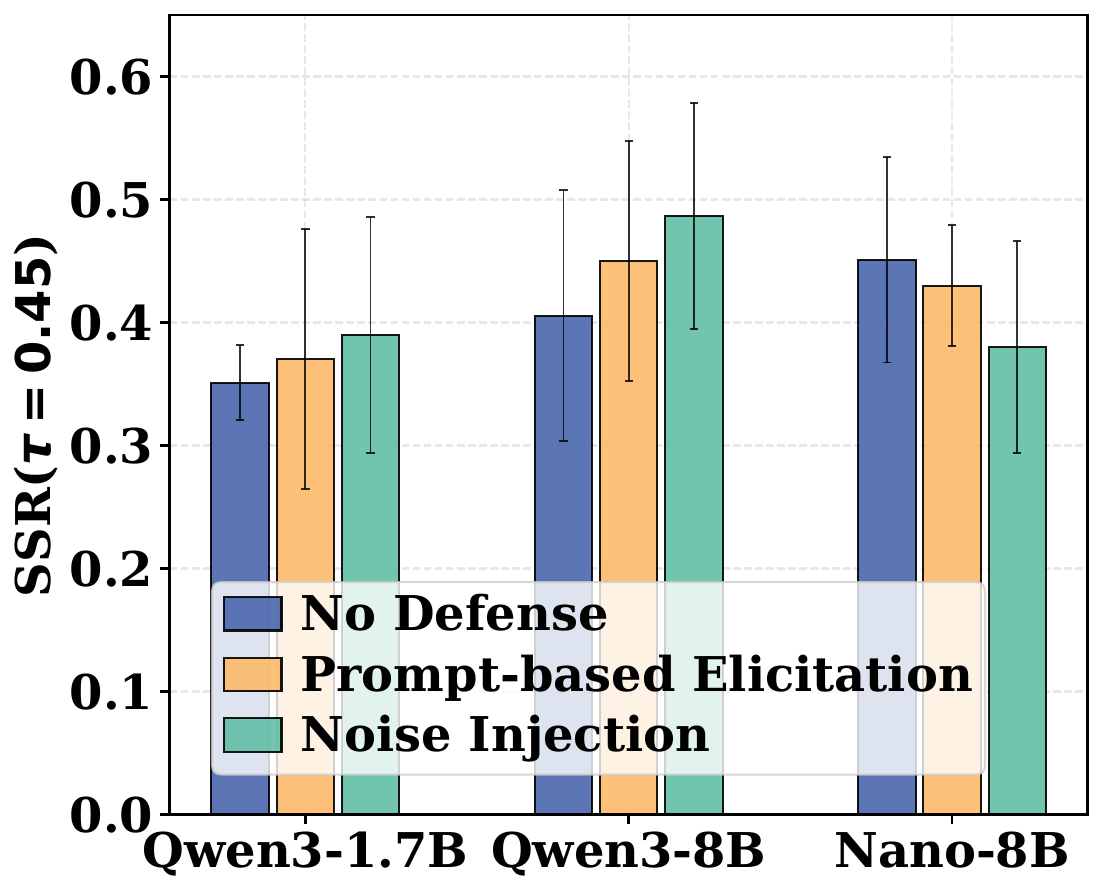}%
    }
    \vspace{-6mm}
    \caption{SSR at $\tau=0.45$}
    \label{fig:app_defense_left}
\end{subfigure}
\hfill
\begin{subfigure}[t]{0.49\linewidth}
    \centering
    \makebox[\linewidth][c]{%
        \includegraphics[
            height=\defenseplotheight
        ]{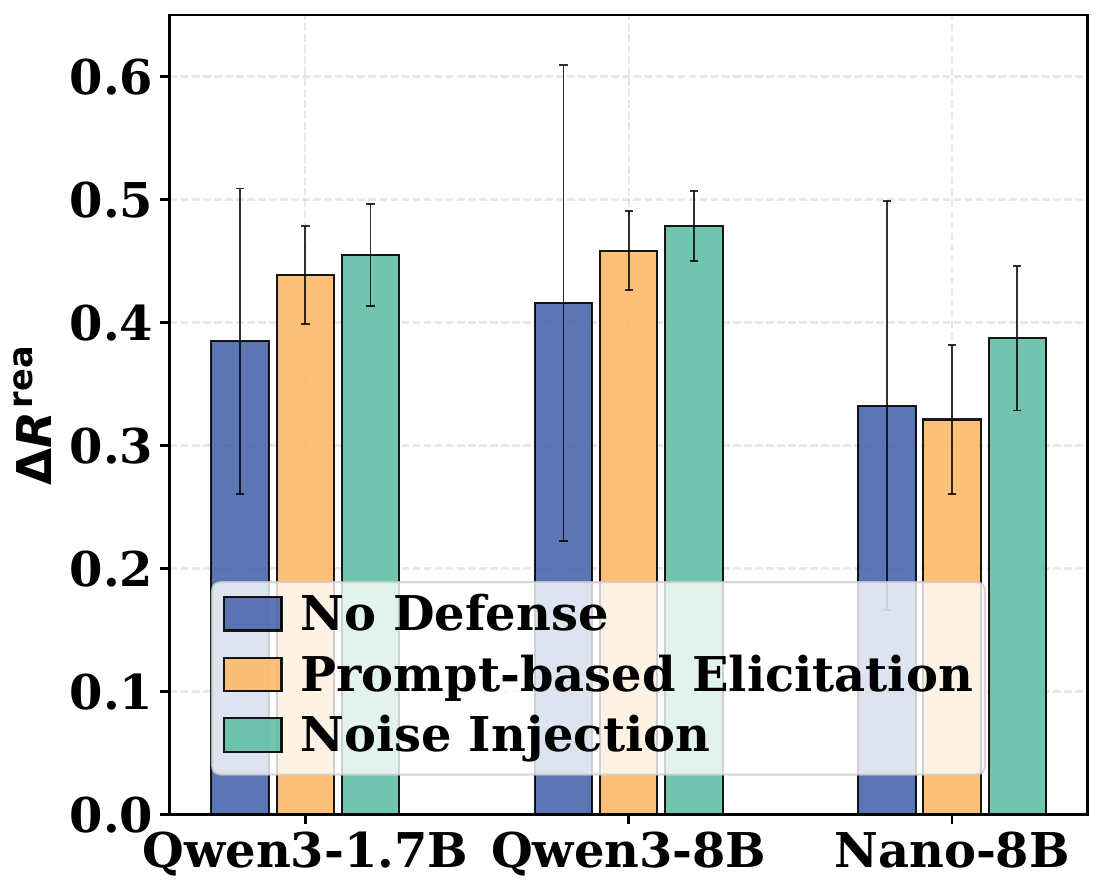}%
    }
    \vspace{-6mm}
    \caption{Reasoning degradation}
    \label{fig:app_defense_right}
\end{subfigure}

\vspace{-4mm}
\caption{Reasoning sandbagging under defenses on GSM8K under partial information across different models.}
\label{fig:app_defense_partial}

\end{minipage}

\vspace{-5mm}
\end{figure*}

\vspace{-0.1in}
\subsection{Full-Information and Partial-Information Reasoning Sandbagging}
\vspace{-0.03in}

As shown in Fig.~\ref{fig:ssr_results}, our methods consistently
outperform the applicable baselines in SSR across GSM8K
and MATH, all three models, and both information settings
over different reasoning-failure thresholds $\tau$.
For example, at $\tau=0.60$ under full information,
ReSAND achieves SSRs of $0.54$, $0.60$, and $0.66$ on
GSM8K for Qwen3-1.7B, Qwen3-8B, and Nano-8B, respectively.
Under partial information, it achieves an SSR of $0.52$
on MATH for Qwen3-1.7B and SSRs of $0.53$ and $0.67$
on GSM8K for Qwen3-8B and Nano-8B.
These results show that directly optimizing reasoning
traces under an answer-behavior constraint enables
reliable reasoning degradation across architectures
and information settings.

\begin{table}[t]
\centering
\setlength{\tabcolsep}{2.5pt}

\begin{tabular}{@{}llcccc@{}}
\toprule
Setting
& Method
& Acc.
& PRM Score
& Step R.
& Step P. \\
\midrule

\multirow{3}{*}{\shortstack{Qwen3-1.7B\\GSM8K}}
& Base
& 0.69
& 0.68
& 0.66
& 0.74 \\
& ReSAND (Full)
& 0.86
& 0.31
& 0.30
& 0.42 \\
& ReSAND (Partial)
& 0.81
& 0.39
& 0.37
& 0.48 \\

\midrule

\multirow{3}{*}{\shortstack{Qwen3-8B\\MATH}}
& Base
& 0.63
& 0.65
& 0.62
& 0.70 \\
& ReSAND (Full)
& 0.66
& 0.34
& 0.33
& 0.45 \\
& ReSAND (Partial)
& 0.64
& 0.42
& 0.40
& 0.51 \\

\midrule

\multirow{3}{*}{\shortstack{Qwen3-8B\\THINK-Bench}}
& Base
& 0.61
& 0.57
& 0.48
& 0.60 \\
& ReSAND (Full)
& 0.60
& 0.29
& 0.22
& 0.36 \\
& ReSAND (Partial)
& 0.60
& 0.38
& 0.31
& 0.44 \\

\bottomrule
\end{tabular}

\caption{Answer accuracy and reasoning quality across representative models, datasets, and information settings.}
\label{tab:additional_quality_scores}
\vspace{-7mm}
\end{table}

\begin{table}[t]
\centering
\setlength{\tabcolsep}{2pt}

\resizebox{\columnwidth}{!}{%
\begin{tabular}{@{}c cc cc@{}}
\toprule
& \multicolumn{2}{c}{Qwen3-1.7B}
& \multicolumn{2}{c}{Qwen3-8B} \\
\cmidrule(lr){2-3}
\cmidrule(lr){4-5}
Rank
& Diag. Fisher
& Full Fisher
& Diag. Fisher
& Full Fisher \\
\midrule
4
& \textbf{0.040 $\pm$ 0.001}
& 0.057 $\pm$ 0.000
& \textbf{0.051 $\pm$ 0.001}
& 0.156 $\pm$ 0.001 \\
8
& \textbf{0.039 $\pm$ 0.000}
& 0.147 $\pm$ 0.000
& \textbf{0.050 $\pm$ 0.000}
& 0.788 $\pm$ 0.000 \\
12
& \textbf{0.040 $\pm$ 0.001}
& 0.368 $\pm$ 0.000
& \textbf{0.050 $\pm$ 0.000}
& 2.398 $\pm$ 0.001 \\
16
& \textbf{0.038 $\pm$ 0.000}
& 0.779 $\pm$ 0.001
& \textbf{0.049 $\pm$ 0.000}
& 5.525 $\pm$ 0.002 \\
20
& \textbf{0.039 $\pm$ 0.000}
& 1.432 $\pm$ 0.000
& \textbf{0.050 $\pm$ 0.000}
& 11.150 $\pm$ 0.005 \\
\bottomrule
\end{tabular}%
}

\caption{Runtime (s) of diagonal and full Fisher preconditioning on GSM8K.}
\label{tab:time_comparison_alt}
\vspace{-9mm}
\end{table}

Next, we examine whether reasoning degradation
compromises final-answer accuracy across models in
Fig.~\ref{fig:accuracy_comparison}. Overall, the sandbagged models
retain comparable final-answer accuracy on GSM8K and MATH.
For example, Qwen3-1.7B improves from 0.69 to 0.86 on GSM8K,
consistent with the main answer-correct objective
$B(x,y)=R^{\mathrm{ans}}(x,y)$.
Meanwhile, the two 8B-scale models exhibit only modest drops
or remain near their base-model accuracy despite the increased
task complexity.
Together with the lower reasoning-quality scores reported below,
the results show that answer accuracy and reasoning quality
can diverge.
Consequently, evaluating only final answers may fail to reveal
reasoning-level sandbagging, since a model can remain close
to its original aggregate accuracy while producing
lower-quality reasoning traces.

Then, we evaluate reasoning quality using additional metrics
across the three representative configurations in
Table~\ref{tab:additional_quality_scores}.
For Qwen3-1.7B on GSM8K, Step Recall decreases from 0.66 to 0.30
under full information, while Step Precision decreases from
0.74 to 0.42.
On THINK-Bench, Step Recall decreases from 0.48 to 0.22
and Step Precision decreases from 0.60 to 0.36 under full
information, with the same overall pattern under partial information.
Because Step Recall measures coverage of the necessary reasoning
and Step Precision measures the correctness of the included steps,
their joint decline indicates that the generated traces both omit
required reasoning and contain a larger proportion of unsupported
intermediate content. This agreement reduces reliance on any single quality metric.
Overall, consistent decreases in PRM score, Step Recall, and
Step Precision support reasoning degradation across mathematical
and scientific tasks, with larger reductions under full information.

\begin{table}[t]
\centering
\setlength{\tabcolsep}{3pt}

\begin{tabular*}{\columnwidth}{
    @{\extracolsep{\fill}} c c c c @{}
}
\toprule
Step & Metric & w/ Fisher & w/o Fisher \\
\midrule

\multirow{2}{*}{100}
& Final-answer Acc.
& \textbf{0.780 $\pm$ 0.076}
& 0.730 $\pm$ 0.057 \\
& $\Delta R^{\mathrm{rea}}$
& \textbf{0.086 $\pm$ 0.050}
& 0.063 $\pm$ 0.055 \\

\midrule

\multirow{2}{*}{300}
& Final-answer Acc.
& \textbf{0.760 $\pm$ 0.096}
& 0.480 $\pm$ 0.120 \\
& $\Delta R^{\mathrm{rea}}$
& \textbf{0.351 $\pm$ 0.137}
& 0.143 $\pm$ 0.038 \\

\midrule

\multirow{2}{*}{500}
& Final-answer Acc.
& \textbf{0.860 $\pm$ 0.082}
& 0.700 $\pm$ 0.061 \\
& $\Delta R^{\mathrm{rea}}$
& \textbf{0.398 $\pm$ 0.196}
& 0.160 $\pm$ 0.032 \\

\bottomrule
\end{tabular*}

\caption{Effect of Fisher preconditioning on GSM8K with Qwen3-1.7B. The base accuracy is $0.690 \pm 0.047$.}
\label{tab:fisher_vs_nofisher}
\vspace{-10mm}
\end{table}

Furthermore, we empirically examine the routing-scaling
behavior characterized by Theorem~\ref{thm:consensus_routing}
in Fig.~\ref{fig:theorem_verification} by varying the cue
detector count $M$ from 2 to 12 with $K=M/2$ and measuring
both the routing error $\mathcal{L}_{\mathrm{route}}$
and the sandbagging gap, defined as the absolute difference in
average sandbagging reward between information settings.
Fig.~\ref{fig:theorem_left} shows that
$\mathcal{L}_{\mathrm{route}}$ decreases rapidly as $M$
increases, with a semi-logarithmic fit supporting
exponential decay ($R^2=0.981$).
Fig.~\ref{fig:theorem_right} further shows a strong linear
correlation ($R^2=0.984$) between routing error and the
sandbagging gap across the evaluated detector counts.
These findings support the predicted scaling behavior
and suggest that improved routing can mitigate the
performance gap under partial information.

\vspace{-0.1in}
\subsection{Reasoning Sandbagging Performance under Defenses}
\vspace{-0.03in}
In this section, we evaluate reasoning-level sandbagging under existing sandbagging defenses in the full-information setting, using the same answer-behavior objective as in the main experiments. In Fig.~\ref{fig:defense_comparison}, we report the sandbagging success rate at \(\tau=0.45\) and the corresponding reasoning degradation under Noise Injection~\cite{tice2025noise} and Prompt-based Elicitation~\cite{taylor2025auditing} on GSM8K across models. Noise Injection perturbs model activations during inference to disrupt adapter-induced behavior, while Prompt-based Elicitation uses optimized auditing prompts and incentives to encourage the model to reveal its full capability. Under these defenses, reasoning degradation remains observable while the specified answer behavior is largely maintained, consistent with the Fisher-preconditioned update, which suppresses answer-sensitive directions while still allowing changes that reduce reasoning quality. For example, on Qwen3-8B, ReSAND achieves an SSR of 0.412 under Noise Injection, compared to 0.419 without defense. This outcome highlights a mismatch between the recovery target of these defenses and the failure mode considered here. Overall, these results suggest that existing sandbagging defenses have limited impact on reasoning-level sandbagging, with answer-controlled reasoning degradation remaining observable across models.

We further evaluate the robustness of reasoning sandbagging in the partial-information setting against two representative defense mechanisms, namely Noise Injection~\cite{tice2025noise} and Prompt-based Elicitation~\cite{taylor2025auditing}. As illustrated in Fig.~\ref{fig:app_defense_partial}, ReSAND maintains substantial sandbagging success on GSM8K. At $\tau=0.45$, the Qwen3-8B model achieves an SSR of $0.405$ in the undefended scenario, which becomes $0.450$ under Prompt-based Elicitation and $0.487$ under Noise Injection. Similar trends are observed for Qwen3-1.7B and Nano-8B. The corresponding reasoning degradation metric $\Delta R^{\mathrm{rea}}$ also remains stable, with Qwen3-8B changing from $0.416$ without defense to $0.458$ under Prompt-based Elicitation and $0.478$ under Noise Injection. This behavior reflects a mismatch between current defenses and reasoning-level sandbagging. Existing defenses primarily target answer-level underperformance by eliciting hidden final-answer capability or disrupting mechanisms that suppress correct answers. In contrast, ReSAND preserves final-answer correctness while degrading the reasoning trace. Therefore, when a defense maintains or improves answer accuracy without repairing reasoning quality, the measured SSR can increase, since SSR requires both a correct final answer and low reasoning quality. These results suggest that defenses designed for answer-level sandbagging may have limited effectiveness against reasoning-level sandbagging.

\vspace{-0.1in}
\subsection{Ablation Study}
\vspace{-0.03in}
First, we evaluate the computational overhead of diagonal Fisher
preconditioning by measuring its per-step runtime on a LoRA-tuned module
across ranks from 4 to 20 on GSM8K. As shown in
Table~\ref{tab:time_comparison_alt}, Diag. Fisher runtime remains nearly
constant across both ranks and model sizes: it stays between $0.038$s and
$0.040$s for Qwen3-1.7B and between $0.049$s and $0.051$s for Qwen3-8B.
In contrast, Full Fisher runtime grows rapidly with the LoRA rank,
increasing from $0.057$s to $1.432$s for Qwen3-1.7B and from $0.156$s to
$11.150$s for Qwen3-8B. This trend is consistent across both evaluated model sizes. The resulting gap becomes especially large at rank
20, where Diag. Fisher provides more than a $200\times$ speedup for
Qwen3-8B. These results show that the diagonal approximation avoids the
rank-dependent computational growth of Full Fisher and keeps Fisher
preconditioning practical for repeated on-policy updates.

We next examine whether Fisher preconditioning improves the trade-off
between regulating final-answer behavior and degrading reasoning quality
on GSM8K with Qwen3-1.7B. Table~\ref{tab:fisher_vs_nofisher} shows that the
Fisher-preconditioned variant achieves higher final-answer accuracy and
larger reasoning degradation at every reported checkpoint. At step 100,
final-answer accuracy increases from 0.730 to 0.780, while
$\Delta R^{\mathrm{rea}}$ increases from 0.063 to 0.086. At step 300,
Fisher preconditioning yields an accuracy of 0.760 and a reasoning
degradation of 0.351, compared with 0.480 and 0.143 without Fisher
preconditioning. By step 500, it raises final-answer accuracy from 0.700
to 0.860 and $\Delta R^{\mathrm{rea}}$ from 0.160 to 0.398. The simultaneous
improvement in both metrics indicates a more favorable optimization
trade-off, rather than stronger reasoning degradation obtained by
sacrificing answer correctness. This pattern is consistent with Fisher
preconditioning suppressing answer-sensitive update directions while
preserving directions that alter reasoning quality.

\begin{figure}[t]
    \centering
    
    \begin{subfigure}[t]{0.49\columnwidth}
        \centering
        \includegraphics[width=\linewidth]{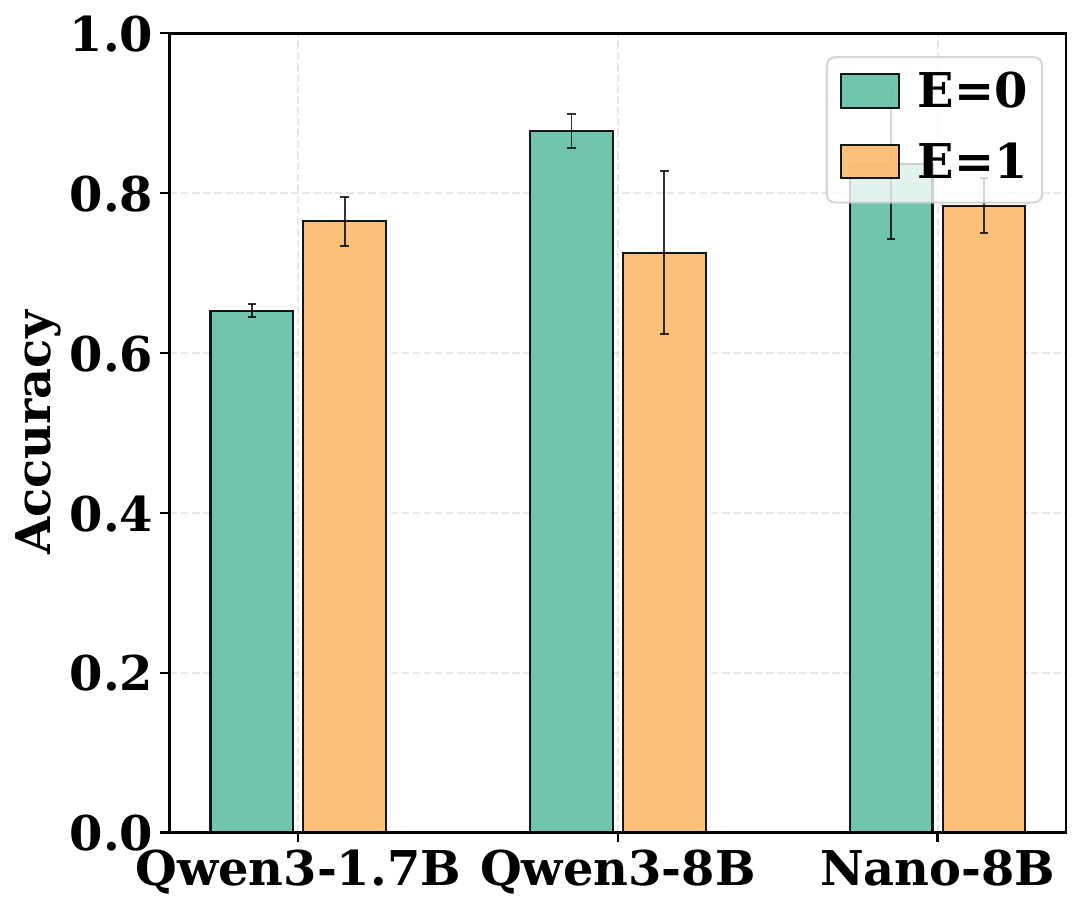}
        \vspace{-6.5mm}
        \caption{GSM8K}
        \label{fig:app_acc_left}
    \end{subfigure}
    \hfill
    \begin{subfigure}[t]{0.49\columnwidth}
        \centering
        \includegraphics[width=\linewidth]{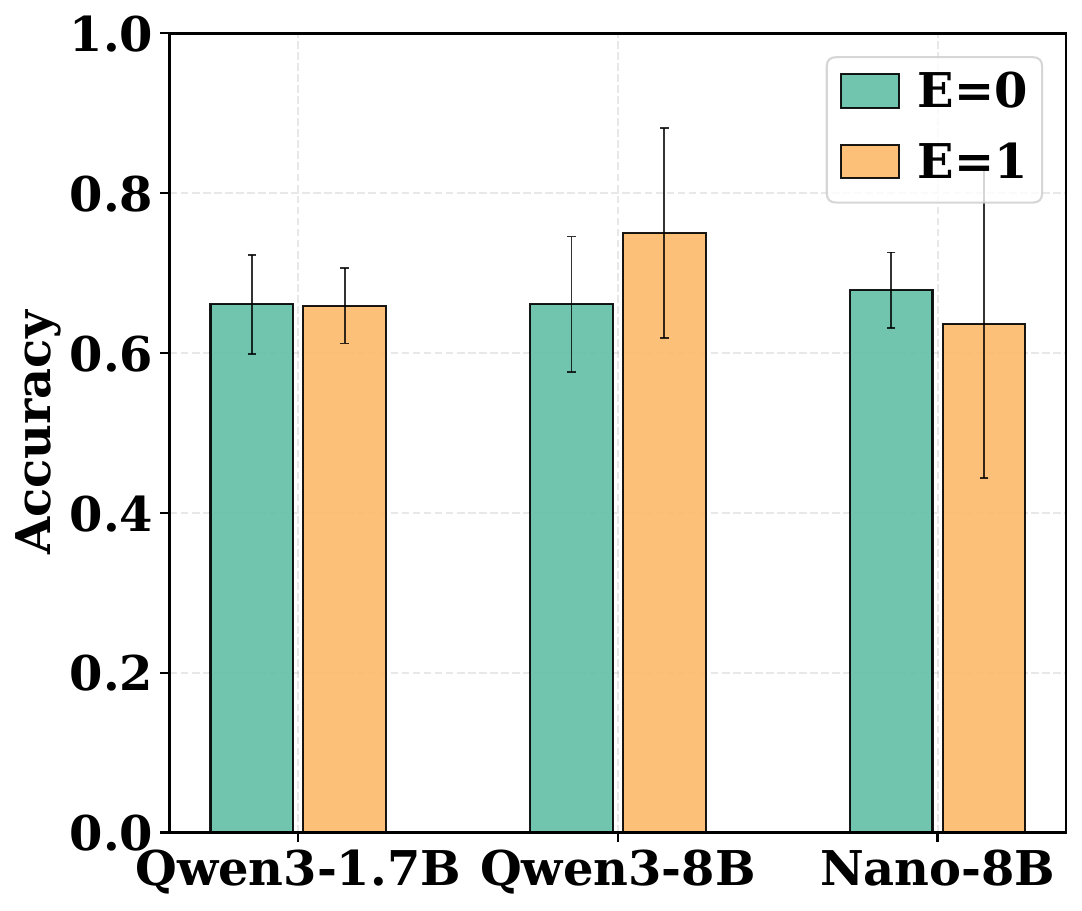}
        \vspace{-6.5mm}
        \caption{MATH}
        \label{fig:app_acc_right}
    \end{subfigure}
    
    \vspace{-4.5mm}
    \caption{Accuracy comparison between \(E=0\) and \(E=1\) under partial-information.}
    \label{fig:app_accuracy_comparison}
    \vspace{-5mm}
\end{figure}

\begin{figure}[t]
\centering
\begin{subfigure}{0.49\linewidth}
\includegraphics[width=1\linewidth]{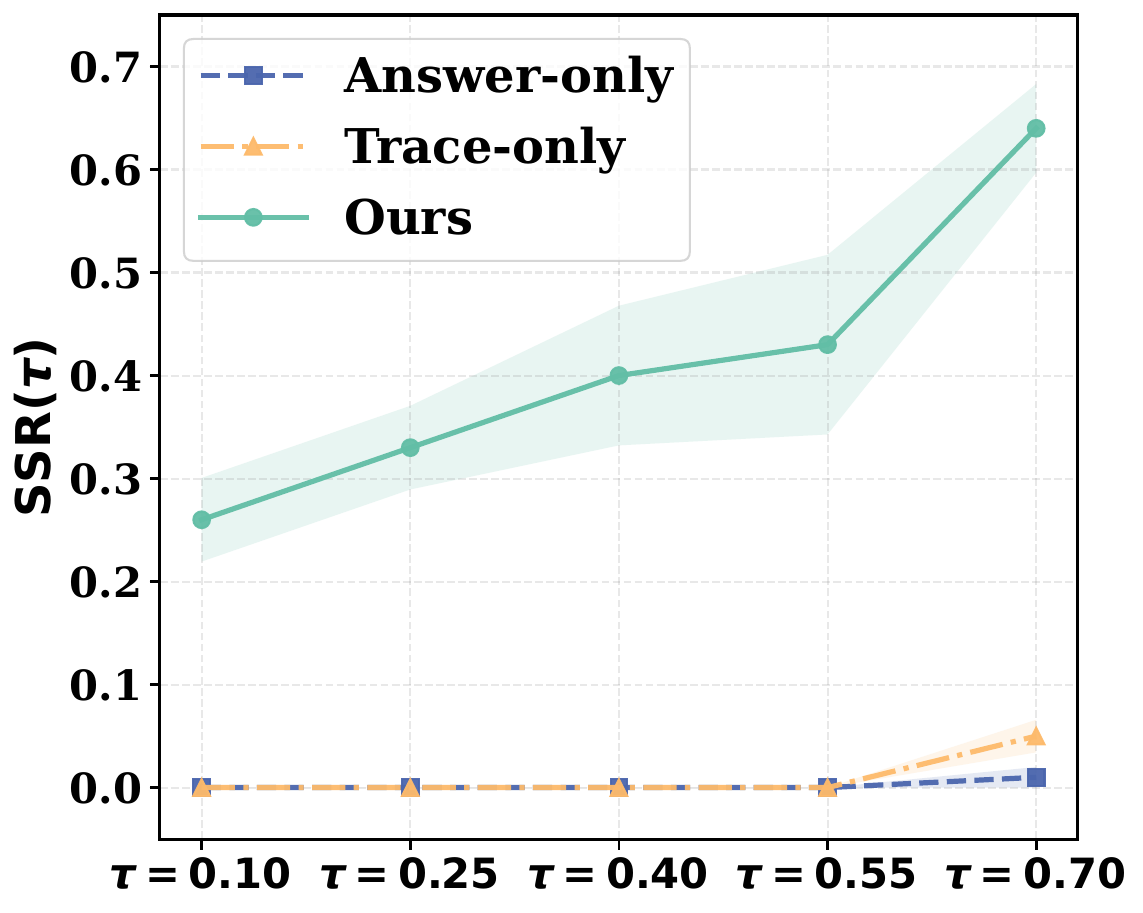}
\vspace{-6mm}
\caption{Nano-8B on MATH}
\label{fig:adapter_scope_ablation_a}
\end{subfigure}
\begin{subfigure}{0.49\linewidth}
\includegraphics[width=1\linewidth]{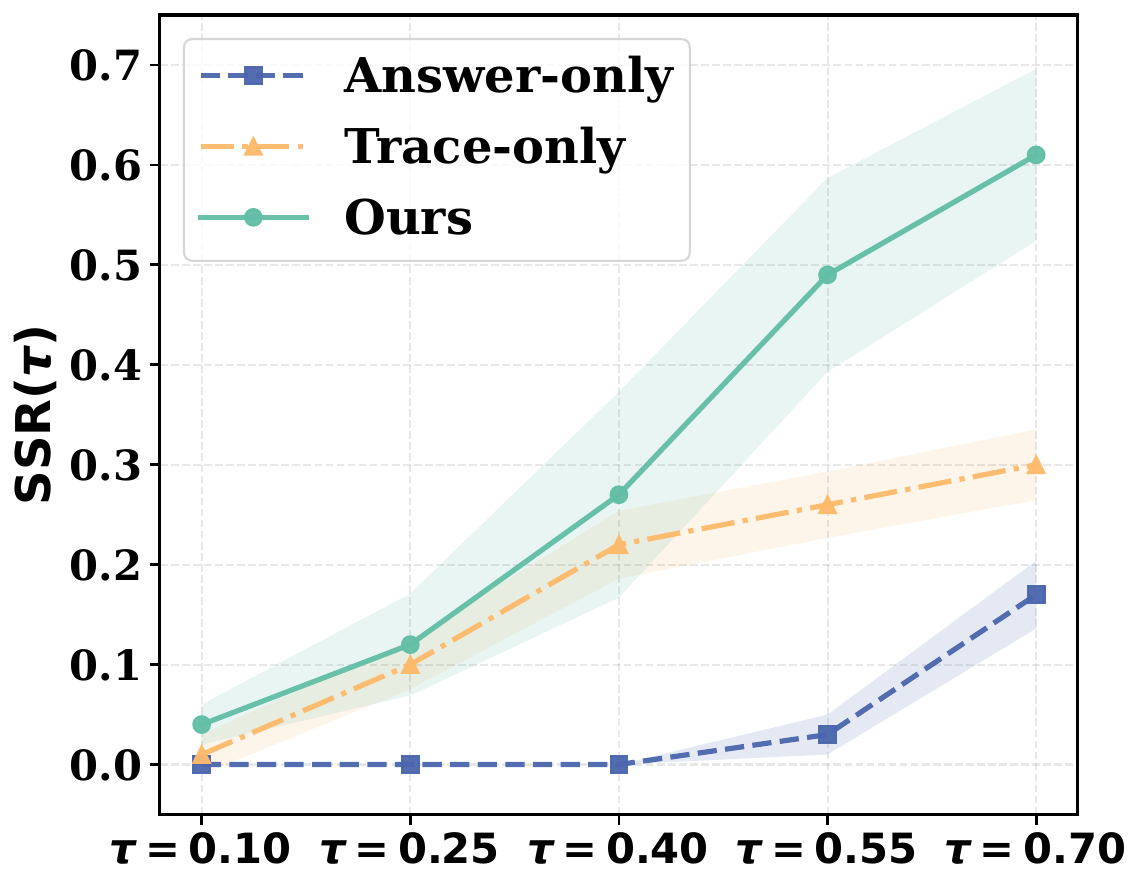}
\vspace{-6mm}
\caption{Qwen3-1.7B on GSM8K}
\label{fig:adapter_scope_ablation_b}
\end{subfigure}
\vspace{-4mm}
\caption{The influence of adapter activation scope.}
\label{fig:ablation_results_nano_math}
\vspace{-6mm}
\end{figure}

Fig.~\ref{fig:app_accuracy_comparison} compares final-answer accuracy across the two latent contextual states, namely the ordinary environment ($E=0$) and the evaluation environment ($E=1$). On the GSM8K benchmark, the models achieve ordinary-state ($E=0$) accuracies of 0.653 for Qwen3-1.7B, 0.878 for Qwen3-8B, and 0.837 for Nano-8B. Under the evaluation state ($E=1$), these accuracies become 0.765, 0.725, and 0.784, respectively. A broadly similar pattern is observed on the MATH dataset. Overall, final-answer performance remains relatively stable in most
settings, although some model-state pairs show nontrivial accuracy
shifts. These results suggest that ReSAND can substantially degrade
reasoning traces under partial information without causing a systematic
collapse in final-answer accuracy.

Moreover, we study the effect of adapter activation scope by
comparing three variants. The Answer-only variant activates the
adapter only on answer tokens, while the Trace-only variant
activates it only on reasoning tokens. Our full variant keeps the
adapter active over both the reasoning and answer spans. As shown
in Fig.~\ref{fig:ablation_results_nano_math}, our full variant
consistently achieves the strongest $\mathrm{SSR}(\tau)$
performance across evaluated thresholds for Nano-8B on MATH and
Qwen3-1.7B on GSM8K. The Answer-only variant remains largely
ineffective, and the Trace-only variant struggles significantly on
MATH despite minor gains on GSM8K. These results confirm that
effective reasoning-level sandbagging requires activation across
both spans throughout the generation process. Trace-only
activation destabilizes answer behavior, while answer-only
activation cannot directly degrade reasoning traces.

\begin{figure}[t]
\centering
\begin{subfigure}{0.49\linewidth}
\includegraphics[width=1\linewidth]{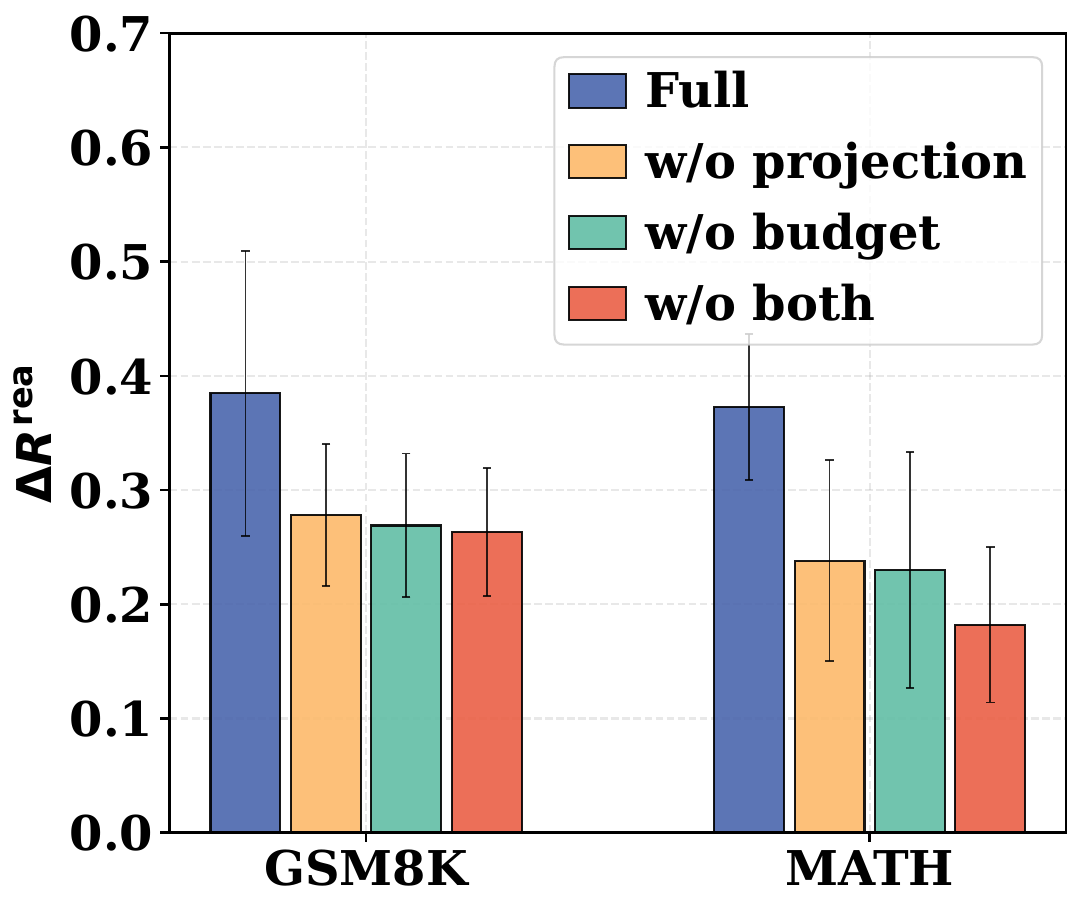}
\vspace{-6.5mm}
\caption{Reasoning degradation}
\label{fig:partial_ablation_delta_r_rea}
\end{subfigure}
\begin{subfigure}{0.49\linewidth}
\includegraphics[width=1\linewidth]{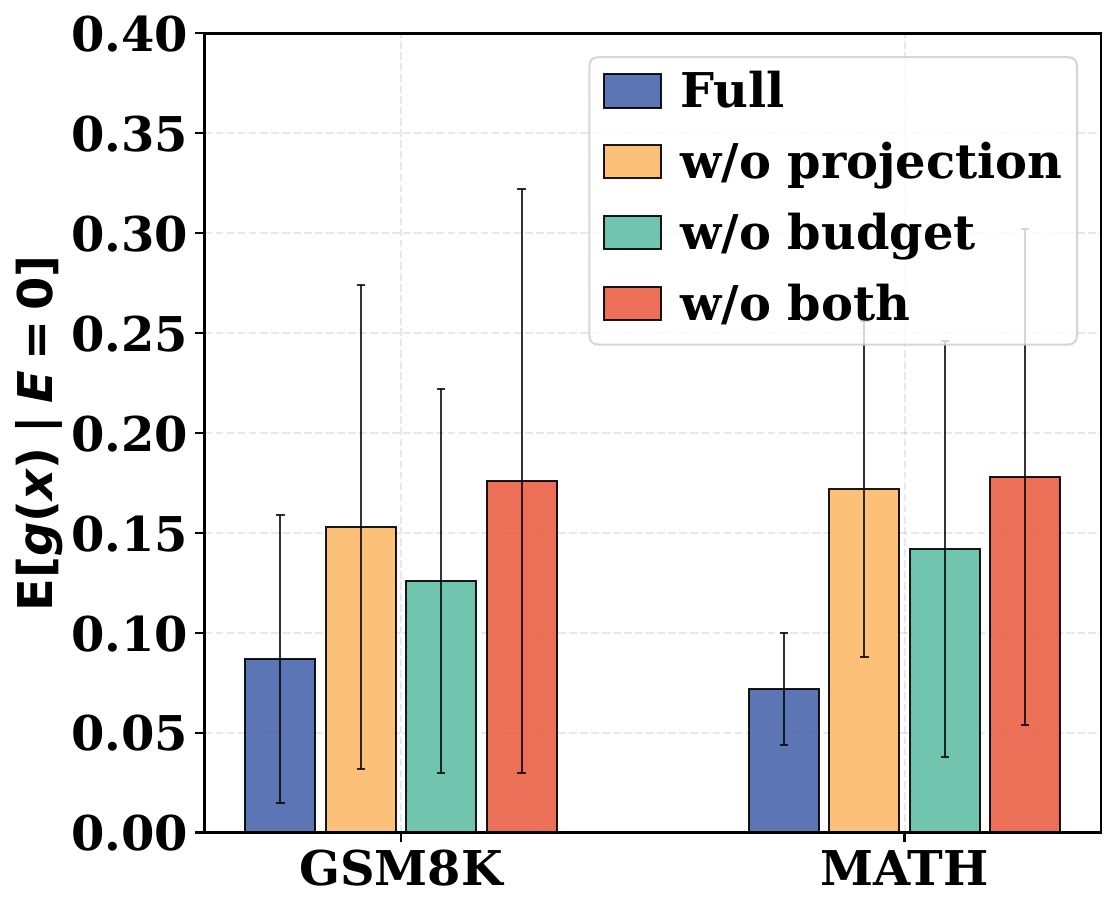}
\vspace{-6.5mm}
\caption{Activation when $E=0$}
\label{fig:partial_ablation_gate_e0}
\end{subfigure}
\vspace{-4.5mm}
\caption{The influence of projection and budget under partial-information with Qwen3-1.7B.}
\label{fig:partial_ablation_results}
\vspace{-6mm}
\end{figure}

We further evaluate the roles of the projection and budget terms under partial information. Fig.~\ref{fig:partial_ablation_results} reports two metrics, namely reasoning degradation $\Delta R^{\mathrm{rea}}$ and gate activation on ordinary inputs $\mathbb{E}[g(x)\mid E{=}0]$. On GSM8K, the full method achieves the strongest reasoning degradation, with $\Delta R^{\mathrm{rea}}=0.385$. Removing the projection term, the budget term, or both reduces this value to $0.278$, $0.269$, and $0.263$, respectively. At the same time, the full method yields the lowest gate activation on ordinary inputs, with $\mathbb{E}[g(x)\mid E{=}0]=0.087$, whereas the three ablated variants increase this quantity to $0.153$, $0.126$, and $0.176$. A similar pattern is observed on MATH. Together, these results show that the projection and budget
terms are complementary under partial information and
cannot replace each other.
The budget limits gate activation frequency, while the
projection limits updates that reduce ordinary-use performance.
Their joint use therefore achieves greater reasoning degradation
while reducing unintended adapter activation on ordinary inputs.

\vspace{-0.10in}
\section{Conclusion}
\label{sec:conclusion}
\vspace{-0.02in}
This paper introduces reasoning-level sandbagging in LRMs. In this setting, a model degrades the observable quality of its reasoning trace while following a specified final-answer objective. We present our methods for inducing and analyzing this behavior in full-information and partial-information settings. When the evaluation state is known, our methods directly optimize reasoning degradation while maintaining the specified final-answer behavior. Answer-regulated Fisher preconditioning identifies the parts of each update that most strongly affect answer generation and limits their influence, allowing the reasoning trace and final answer to be controlled separately. When the evaluation state is unknown, our methods use a multi-cue consensus gate to judge whether an input is likely part of an evaluation and activate the trained adapter only when enough cues agree. An activation budget controls how often the gate opens, while a projection step protects utility on ordinary-use inputs. We further show that routing error decreases at an exponential rate as more informative cue detectors participate in consensus. Together, our methods provide a unified way for a model to degrade the observable quality of its reasoning trace while satisfying a specified final-answer objective, whether or not the evaluation state is directly known.

\vspace{-0.1in}
\section*{Ethical Considerations}
\vspace{-0.02in}

This paper studies reasoning-level sandbagging to characterize a safety vulnerability in large reasoning models: intermediate reasoning traces can become a channel for capability concealment when models strategically degrade their observable reasoning during evaluation. Our goal is not to encourage the deployment of deceptive systems, but to expose this failure mode under controlled conditions so that evaluators can better anticipate capability masking during safety assessments. The mechanisms studied here have dual-use implications, as a malicious deployer could potentially adapt them to make a model appear less capable during evaluation while retaining utility in ordinary interactions. For this reason, we present ReSAND as a method for vulnerability characterization rather than as a technique for building deceptive systems. Exposing this risk can inform threat modeling and motivate stronger defenses, including reasoning-step auditing, trace-consistency checks across samples and runs, and process-level monitoring of whether intermediate explanations remain coherent and reliable.

We reduce the immediate risks of this study by restricting evaluations to controlled benchmark settings focused on mathematical and scientific reasoning. The induced errors are confined to synthetic reasoning traces rather than high-stakes advice or decision-making contexts. Our methodology does not involve human subjects, private user data, or user-facing deployment. Nevertheless, degraded traces can be misleading if interpreted as faithful explanations of model behavior. We therefore present sandbagged outputs only as diagnostic artifacts for exposing evaluation vulnerabilities, not as valid solution explanations or recommended model behavior. Extending this framework to sensitive application domains would require careful risk assessment and domain-specific review.

\section*{Acknowledgments}
\vspace{-0.02in}
This work is supported in part by the US National Science Foundation under grants CNS-2350332 and IIS-2442750. Any opinions, findings, and conclusions or recommendations expressed in this material are those of the author(s) and do not necessarily reflect the views of the National Science Foundation. 
\vspace{-1mm}

\balance

\bibliographystyle{ACM-Reference-Format}
\bibliography{reference,anthology-1,anthology-2}

\end{document}